\documentclass{article}

\usepackage{iclr2027_conference,times}

\usepackage{amsmath,amsfonts,bm}

\def\eqref#1{equation~\ref{#1}}

\def\1{\bm{1}}

\DeclareMathAlphabet{\mathsfit}{\encodingdefault}{\sfdefault}{m}{sl}
\SetMathAlphabet{\mathsfit}{bold}{\encodingdefault}{\sfdefault}{bx}{n}

\usepackage{amsmath}
\usepackage{amssymb}
\usepackage{bm}
\usepackage{graphicx}
\usepackage{float}
\usepackage{capt-of}
\usepackage{wrapfig}
\usepackage{xcolor}
\usepackage{colortbl}
\usepackage{booktabs}
\usepackage{hyperref}
\usepackage{url}

\title{CoSplat: Complementary Surface Geometry Learning for Generalizable Surface Reconstruction}

\newsavebox{\authorRowBox}
\newcommand{\fitAuthorRow}[1]{%
  \sbox{\authorRowBox}{#1}%
  \ifdim\wd\authorRowBox>\dimexpr\textwidth-2\tabcolsep\relax
    \resizebox{\dimexpr\textwidth-2\tabcolsep\relax}{!}{\usebox{\authorRowBox}}%
  \else
    \usebox{\authorRowBox}%
  \fi}
\author{%
\fitAuthorRow{Fance Wei$^{1}$, Yanan He$^{1}$, Zhetong Yan$^{1}$, Siwen Quan$^{2}$, Pei An$^{3}$, Jiaqi Yang$^{1\dagger}$}\\
$^{1}$Northwestern Polytechnical University\\
$^{2}$Chang'an University\\
$^{3}$Huazhong University of Science and Technology\\
\texttt{\{weifance12,heyanan123,yzt0619\}@mail.nwpu.edu.cn}\\
\texttt{siwenquan@chd.edu.cn, anpei96@hust.edu.cn, jqyang@nwpu.edu.cn}%
}

\iclrfinalcopy

\begin{document}

\maketitle

\vspace{\dimexpr-0.3in-\intextsep+1pt\relax}
\begin{figure}[H]
    \centering
    \includegraphics[width=\linewidth]{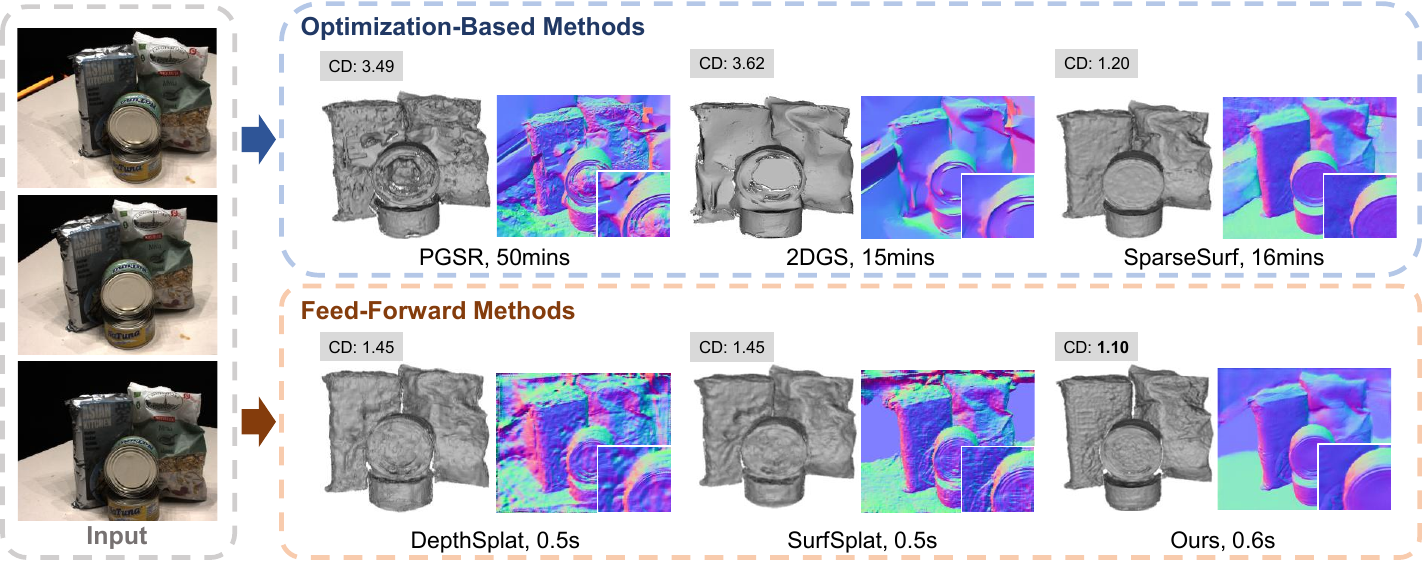}
    \caption{\textbf{Comparison of representative methods.} CoSplat reconstructs
    high-quality surfaces with continuous geometry and preserved details in a
    single feed-forward pass.}
    \label{fig:teaser}
\end{figure}
\vspace{-\baselineskip}

\begin{abstract}
Feed-forward Gaussian Splatting enables efficient surface reconstruction from sparse views, yet the geometry of its predicted primitives remains ambiguous under rendering-driven supervision. Specifically, distinct primitive configurations can produce similar renderings, as geometric errors can be compensated for by adjustments to appearance parameters. To resolve this ambiguity, we propose CoSplat, a feed-forward 2DGS framework that explicitly constrains surfel geometry. We first introduce Geometry-Calibrated Normal Supervision to directly regularize primitive orientations and mitigate geometric drift caused by geometry-appearance compensation. Since local normal constraints are insufficient to recover globally coherent geometry from sparse views, we further propose Confidence-Guided Tangent-Plane Depth Propagation, which translates reliable local orientations into surface-aligned depth hypotheses and validates them using multi-view geometric evidence, thereby promoting globally coherent surface reconstruction. Extensive experiments on DTU, BlendedMVS and ETH3D demonstrate that CoSplat achieves state-of-the-art surface reconstruction accuracy among feed-forward Gaussian methods while retaining efficient inference.\footnote{Code is available at \url{https://github.com/fancyweiii/CoSplat}.}
\end{abstract}
\begingroup
  \renewcommand{\thefootnote}{\fnsymbol{footnote}}
  \footnotetext[2]{Corresponding author.}
\endgroup

\section{Introduction}
\label{sec:introduction}
Reconstructing accurate 3D surfaces from multi-view images is a long-standing
problem in computer vision and graphics. Conventional approaches, whether
modeling scenes as neural implicit fields such as NeRF~\citep{mildenhall2020nerf},
VolSDF~\citep{yariv2021volume}, and
NeuS~\citep{wang2021neus}, or utilizing explicit
3DGS~\citep{kerbl3Dgaussians} and its surface-oriented
variants such as 2DGS~\citep{Huang2DGS2024} and PGSR~\citep{10747190}, fundamentally
rely on per-scene optimization. Despite achieving high-fidelity geometry,
these per-scene methods require time-consuming optimization for every new
scene, severely limiting their scalability. To overcome the per-scene
bottleneck, feed-forward frameworks have emerged. Unlike early implicit
methods such as VolRecon~\citep{Ren_2023_CVPR}
and ReTR~\citep{liang2023retr} that retain
costly volumetric inference, recent explicit Gaussian methods such as
pixelSplat, MVSplat, DepthSplat, and HiSplat~\citep{charatan23pixelsplat,
chen2024mvsplat,xu2024depthsplat,tang2025hisplat}
bypass per-scene optimization entirely
by directly predicting primitives. However, their rendering-driven
supervision leaves primitive geometry ambiguous, particularly under sparse input views.

\begin{figure}[t]
    \centering
    \includegraphics[width=\linewidth]{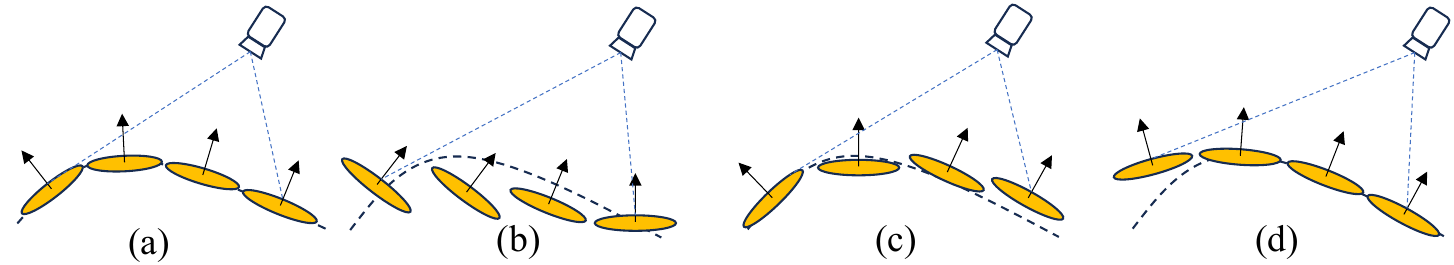}
    \caption{\textbf{Geometric ambiguity in rendering-oriented feed-forward
    reconstruction.} (a) The ground-truth surface;
    (b) underconstrained orientations biased toward the camera;
    (c) supervised by monocular normals but misaligned with the reconstructed geometry;
    (d) locally self-consistent distortions caused by inaccurate depth estimates.
    Figure~\ref{fig:normal_supervision_ablation} provides additional details.}
    \label{fig:rendering_ambiguity}
    \vspace{-\baselineskip}
\end{figure}

An accurate surface intrinsically requires surfels to possess geometrically
correct orientations and spatially coherent centers, while preserving genuine
discontinuities and fine structures. However, without explicit geometric
constraints, rendering-driven supervision allows attributes such as appearance,
opacity, and scale to freely compensate for geometric errors. As illustrated
in Fig.~\ref{fig:rendering_ambiguity}(b), surfels can simply face the input
camera while still reproducing similar images. Thus, photometrically equivalent
renderings do not necessarily imply geometrically equivalent surfaces.

To constrain this under-determined geometry, existing methods introduce
additional geometric cues. MeshSplat~\citep{chang2026meshsplat}
supervises predicted surfel normals using a pretrained monocular normal model,
providing independent local shape cues when sparse-view image evidence is
insufficient. However, a pixel-wise normal constrains orientation along a
camera ray but leaves the surface position on that ray undetermined, so
correctly oriented surfels may still form a fragmented surface, as in
Fig.~\ref{fig:rendering_ambiguity}(c). In contrast,
SurfSplat~\citep{he2026surfsplat} derives local surface
constraints from predicted depth to determine surfel rotations. Because these
constraints are coupled with the predicted centers, they encourage positional
continuity and remain aligned with the current reconstruction. Nevertheless,
inaccurate or over-smoothed depth can yield a distorted yet locally
self-consistent surface, as in Fig.~\ref{fig:rendering_ambiguity}(d). The desired
reconstruction must instead combine accurate orientations with consistent
positions to recover the surface in Fig.~\ref{fig:rendering_ambiguity}(a). For
Gaussian surfels, the center and orientation of each surfel jointly define a
local tangent plane. Reliable normals therefore provide the bridge
between accurate orientation and positional coherence.

Although both monocular and depth-derived cues constrain surface normals, they play fundamentally distinct roles
in feed-forward reconstruction. Depth-derived local geometry is intrinsically coupled with the predicted 3D 
positions, making it ideal for establishing a robust local reference frame. In contrast, monocular normal priors 
are estimated independently of the recovered multi-view geometry. Rather than overriding this geometric base, they 
excel at capturing challenging details that the reconstruction itself fails to resolve. Treating these two
cues as interchangeable full-field targets ignores their asymmetric contributions.
This forces the network to compromise between incompatible absolute
orientations. This raises a fundamental question:
\textbf{Can a feed-forward model incorporate monocular details while preserving consistency with the reconstructed geometry?}

To answer this, we present CoSplat, a feed-forward 2DGS surface reconstruction framework.
We introduce Geometry-Calibrated Normal Supervision (GCNS), which decomposes normal supervision according
to the asymmetric roles of the two cues: the depth-derived frame anchors the absolute
orientation, while the monocular prior contributes solely local angular detail.
This asymmetric supervision yields detail-preserving normals compatible with the predicted
surfel positions. 
Using these normals, we further design Confidence-Guided Tangent-Plane Depth Propagation (TDP)
to constrain surfel positions by filtering propagated depth hypotheses
with geometric confidence and validating them using multi-view evidence,
thereby promoting complete and accurate surface reconstruction.
Our contributions are summarized as follows:

\begin{itemize}
    \item We propose \textbf{CoSplat}, a feed-forward 2DGS framework that couples complementary constraints on surfel orientations and positions to improve sparse-view surface reconstruction.

    \item We introduce \textbf{GCNS}, \textbf{an asymmetric normal supervision scheme} that calibrates the monocular
    normal prior to the geometry-derived reference while preserving both the geometric base and monocular
    detail. The learned normals further constrain surfel positions through \textbf{TDP}.

    \item We conduct experiments on DTU, BlendedMVS and ETH3D datasets. CoSplat achieves state-of-the-art
    among feed-forward Gaussian methods while retaining high efficiency.
\end{itemize}

\section{Related Work}
\label{sec:related_work}
\paragraph{Per-scene 3D Reconstruction.}
Classical systems such as COLMAP~\citep{10.1007/978-3-319-46487-9_31} estimates and fuses depth maps.
Later multi-view stereo methods exploit non-local geometric
priors~\citep{10376752,11344745}.
NeRF~\citep{mildenhall2020nerf} models scenes as implicit neural fields,
later adapted for surface
reconstruction~\citep{yariv2021volume,wang2021neus}.
3DGS~\citep{kerbl3Dgaussians}
uses explicit Gaussian primitives for efficient optimization and
rendering, and SuGaR, 2DGS, PGSR, Gaussian Surfels, and GOF~\citep{
guedon2023sugar,Huang2DGS2024,10747190,Dai2024GaussianSurfels,Yu2024GOF}
adapt Gaussians for surface extraction. All require sufficient observations
and per-scene computation.

\paragraph{Sparse-view Surface Reconstruction.}
With sparse inputs, incomplete correspondence leaves per-scene reconstruction
underconstrained. Additional priors regularize implicit reconstruction from few
views~\citep{Jain_2021_ICCV,Niemeyer2021Regnerf,Yang2023FreeNeRF,
wang2022sparsenerf,huang2024neusurf}.
DNGaussian, CoR-GS, FSGS, Sparse2DGS, FatesGS, and SparseSurf~\citep{
Li_2024_CVPR,zhang2024cor,zhu2024fsgs,11095032,
huang2025fatesgs,gu2026sparsesurf}
regularize sparse-view Gaussian optimization with depth, consistency, or
geometric priors. These
priors reduce sparse-view degeneracy, but optimization can still overfit the
observed cameras. The resulting geometry may explain the input images without
matching the underlying surface.

\paragraph{Generalizable 3D Reconstruction.}
Feed-forward methods learn cross-scene priors from large multi-scene datasets.
These priors support efficient inference and multi-view-consistent geometry
under sparse observations. MVSNet, TransMVSNet, and
MonoMVSNet~\citep{yao2018mvsnet,ding2022transmvsnet,monomvsnet}
predict multi-view depth maps for surface fusion.
Other feed-forward methods infer implicit geometry from image
features~\citep{Ren_2023_CVPR,liang2023retr,na2024uforecon}.
Splatter Image, pixelSplat, MVSplat, DepthSplat,
HiSplat, and MonoSplat~\citep{szymanowicz24splatter,charatan23pixelsplat,
chen2024mvsplat,xu2024depthsplat,tang2025hisplat,Liu_2025_CVPR}
directly predict Gaussian representations. IDESplat refines depth
estimates, while MeshSplat and SurfSplat target feed-forward
surface reconstruction~\citep{Long_2026_CVPR,chang2026meshsplat,
he2026surfsplat}.
Rendering-oriented Gaussian
predictors can compensate for inaccurate centers
or orientations through appearance, opacity, and covariance, producing
high-fidelity images but blurred or fragmented surfaces. CoSplat instead learns
surface orientations. It uses them to propagate and refine depth with
multi-view evidence.

\section{Method}
\label{sec:method}
\subsection{Overview}
\label{sec:method_overview}

\begin{figure}[t]
    \centering
    \includegraphics[width=\linewidth]{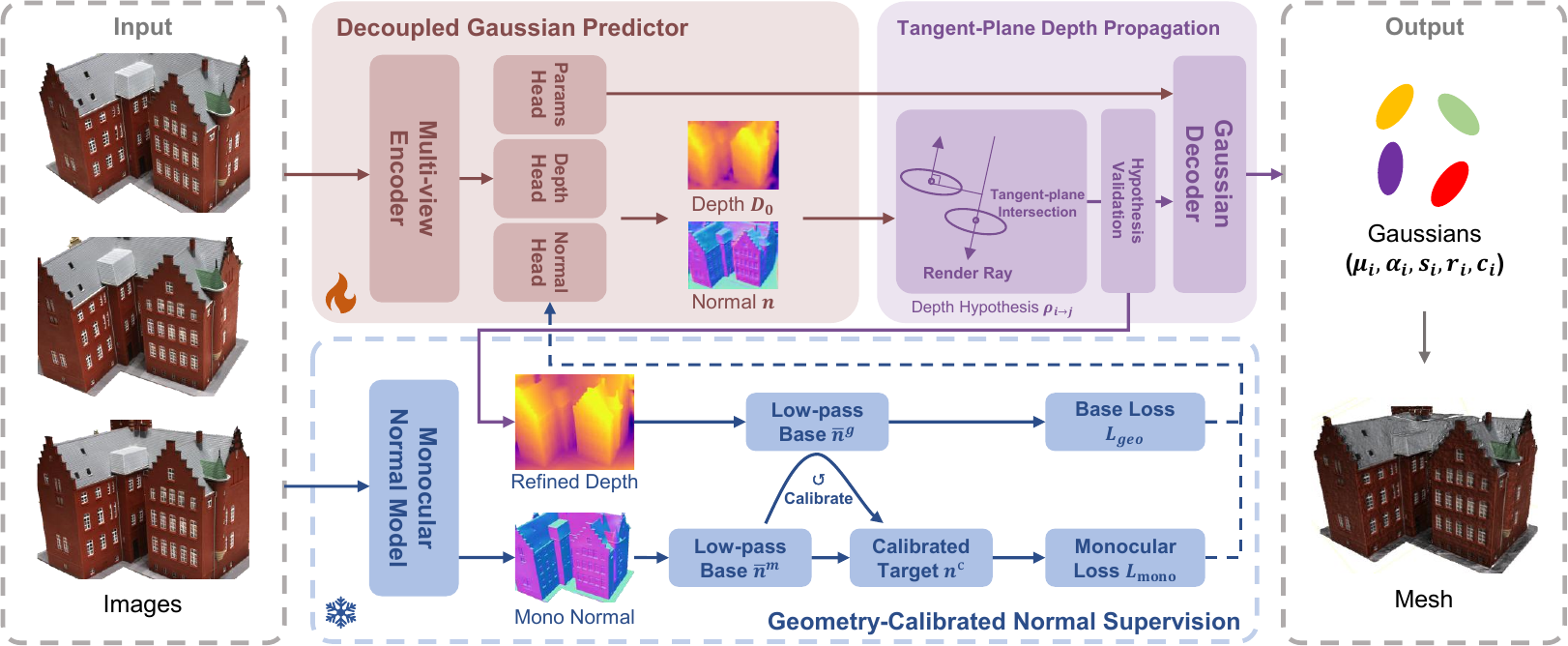}
    \caption{\textbf{Overview of CoSplat.} CoSplat uses a multi-view
    encoder with GCNS and TDP to predict
    Gaussian attributes in a single forward pass.
    (a) \textbf{Geometry-Calibrated Normal Supervision} uses a
    geometry-derived local orientation base and transfers the monocular angular
    residual to predict surfel normals.
    (b) \textbf{Confidence-Guided Tangent-Plane Depth Propagation} combines the
    learned normals with coarse depth to construct surface-aligned hypotheses.
    It validates and aggregates these hypotheses to produce refined depth.}
    \label{fig:pipeline}
\end{figure}

Given a set of $V$ calibrated sparse-view images
$\mathcal{I}=\{\mathbf{I}_i\in\mathbb{R}^{H\times W\times 3}\}_{i=1}^{V}$,
let their camera projection matrices be
$\mathcal{P}=\{\mathbf{P}_i=\mathbf{K}_i
[\mathbf{R}_i\mid\mathbf{t}_i]\}_{i=1}^{V}$, where $\mathbf{K}_i$ is the
intrinsic matrix and $\mathbf{R}_i,\mathbf{t}_i$ specify the camera pose. We
learn a feed-forward reconstruction network $f_{\theta}$ that maps
the calibrated observations to a set of 2D Gaussian surfels,
\begin{equation}
    f_{\theta}(\mathcal{I},\mathcal{P})
    \longrightarrow
    \mathcal{G}=
    \left\{
    (\boldsymbol{\mu}_k,\mathbf{R}_k,\mathbf{s}_k,
    \alpha_k,\mathbf{c}_k)
    \right\}_{k=1}^{M}.
    \label{eq:feedforward_2dgs_mapping}
\end{equation}
For the $k$-th surfel, $\boldsymbol{\mu}_k\in\mathbb{R}^{3}$ denotes its
center, $\mathbf{R}_k\in\mathrm{SO}(3)$ its orientation,
$\mathbf{s}_k\in\mathbb{R}_{+}^{2}$ its in-plane scale, $\alpha_k$ its
opacity, and $\mathbf{c}_k$ its spherical harmonics.
Fig.~\ref{fig:pipeline} summarizes the pipeline. Following
DepthSplat~\cite{xu2024depthsplat}, we use a
CNN--Transformer multi-view encoder. The encoder
predicts per-view depth, normals, and the remaining pixel-aligned Gaussian
attributes. Camera parameters convert the depth and normals into Gaussian
centers and rotations. GCNS improves their geometric consistency using
DSINE~\cite{bae2024dsine} as a frozen monocular normal
prior to learn surfel normals compatible with the reconstructed positions.
TDP then combines the normals with coarse depth
and constructs surface-aligned depth hypotheses for validation. The refined
depth determines the surfel centers used for the final reconstruction.

\subsection{Geometry-Calibrated Normal Supervision}
\label{sec:normal_supervision}
Rendering supervision alone weakly constrains Gaussian surfel orientations, motivating explicit orientation supervision. We therefore introduce a dedicated normal predictor to estimate normals from the input views. Its supervision must preserve local detail while remaining
compatible with the reconstructed geometry. Monocular normal priors provide
fine-grained local shape cues in photometrically challenging regions. In
contrast, depth-derived local geometry provides a local orientation base tied
to the predicted surface positions. We treat these cues as complementary
rather than interchangeable supervision targets. GCNS resolves disagreement
between their local orientation bases: it retains the geometry-derived base
and transfers only the angular residual of the monocular prior.

\paragraph{Plane-consistent geometric reference construction and supervision.}

For a pixel $p$, we obtain its Gaussian center $\mathbf P_p$ by
back-projecting the predicted depth along the corresponding camera ray. We
estimate two local tangent directions from valid horizontal and vertical
neighbors and compute the geometry-derived normal as
\begin{equation}
    \mathbf{n}^{g}_p = \operatorname{normalize}\!\left(
        \left(\mathbf{P}_{p_x^+} - \mathbf{P}_{p_x^-}\right)
        \times
        \left(\mathbf{P}_{p_y^+} - \mathbf{P}_{p_y^-}\right)
    \right).
    \label{eq:geometry_reference_normal}
\end{equation}
Neighbors crossing depth discontinuities are excluded to prevent local planes
from spanning different surfaces. For a normal field $\mathbf n$ and
reliability $w$, we define the image-guided low-pass operator
\begin{equation}
    \mathcal B(\mathbf n;w)_p=\operatorname{normalize}\!\left(
    \frac{\sum_{q\in\mathcal N(p)}a_{pq}w_q\mathbf n_q}
         {\sum_{q\in\mathcal N(p)}a_{pq}w_q}\right),\quad
    a_{pq}=k^s_{pq}\exp\!\left(-\frac{\|\mathbf I_p-\mathbf I_q\|_1}
    {3\tau_c}\right),
    \label{eq:edge_aware_normal_lowpass}
\end{equation}
where $k^s_{pq}$ is a spatial kernel. The associated support is
$\mathcal S(w)_p=\sum_q a_{pq}w_q/\sum_q a_{pq}$. We construct the depth
reliability $w^d$ by masking invalid neighbors and depth discontinuities and
down-weighting uncertain depth estimates. Applying the operator gives the local
orientation base $\overline{\mathbf n}=\mathcal B(\mathbf n;w^d)$ and the
geometry-derived base $\overline{\mathbf n}^{g}=\mathcal B(\mathbf n^g;w^d)$,
which serves as the geometric reference for both anchor supervision and
monocular calibration. We set $w^g=\mathcal S(w^d)$ and constrain the coarse
normal orientation with
the anchor loss
\begin{equation}
    \mathcal{L}_{\mathrm{geo}} =
    \frac{
        \sum_p w_p^{g}
        \left(1-\overline{\mathbf{n}}_p \cdot
        \overline{\mathbf{n}}^{g}_p\right)
    }{
        \sum_p w_p^{g}
    }.
    \label{eq:geometry_normal_loss}
\end{equation}

\paragraph{Reference-calibrated monocular normal supervision.}

Let $\mathbf n^m$ be the prediction of a frozen monocular normal prior and
$m^m$ its validity mask. We define the monocular base as
$\overline{\mathbf n}^m=\mathcal B(\mathbf n^m;m^m)$. Using $\mathbf n^m$
directly as another absolute target can conflict with the geometry-derived
base. We instead compute the minimal rotation $\mathbf A_p$ that aligns the
monocular base with the geometry-derived base and apply the same rotation to
the full monocular normal:
\begin{equation}
    \mathbf A_p=\operatorname{Rot}_{\min}\!\left(
    \overline{\mathbf n}^m_p\!\rightarrow\!\overline{\mathbf n}^g_p\right),
    \qquad
    \mathbf n^c_p=\operatorname{normalize}(\mathbf A_p\mathbf n^m_p).
    \label{eq:calibrated_normal_target}
\end{equation}
Because rotations preserve inner products and
$\mathbf A_p\overline{\mathbf n}^m_p=\overline{\mathbf n}^g_p$, the angular
residual relative to the local base is preserved exactly:
\begin{equation}
    d_{\mathbb{S}^2}(\mathbf n^c_p,\overline{\mathbf n}^g_p)
    =d_{\mathbb{S}^2}(\mathbf n^m_p,\overline{\mathbf n}^m_p),
    \qquad
    d_{\mathbb{S}^2}(\mathbf a,\mathbf b)=\arccos(\mathbf a^\top\mathbf b).
    \label{eq:angular_residual_preservation}
\end{equation}
Thus, $\mathbf n^c$ is obtained by calibrating the monocular normal to the
geometry-derived base while retaining its angular residual. Its weight is
$w_p^c=m_p^{\mathrm{fg}}\min\{w_p^g,\mathcal S(m^m)_p\}$. We supervise the
full-resolution normal using a robust angular loss,
\begin{equation}
    \mathcal{L}_{\mathrm{mono}} =
    \frac{
        \sum_p w_p^{c}
        \left(
            \sqrt{
            \left(1-\mathbf{n}_p \cdot \mathbf{n}^{c}_p\right)^2
                + \epsilon^2
            } - \epsilon
        \right)
    }{
        \sum_p w_p^{c}
    },
    \label{eq:monocular_normal_loss}
\end{equation}
where $\mathbf{n}^{c}_p$ is the calibrated target,
$w_p^{c}$ masks and weights pixels supported by both cues, and $\epsilon$ is a
small constant that makes the angular penalty robust near zero.
The complete normal supervision combines both objectives as
$\mathcal{L}_{\mathrm{normal}}=\mathcal{L}_{\mathrm{geo}}+
\mathcal{L}_{\mathrm{mono}}$.
The resulting field preserves the monocular detail and remains
compatible with the reconstructed geometry. It orients the predicted 2D
Gaussian surfels.

\subsection{Confidence-Guided Tangent-Plane Depth Propagation}
\label{sec:tangent_plane_propagation}

GCNS provides orientations compatible with the reconstructed geometry, but
orientations alone do not ensure a coherent surface. Independently predicted
Gaussian centers may remain inconsistent with the recovered normal field.
Inspired by prior work on tangent-plane
propagation~\citep{wei2019joint,zhao2023ntpp}, we link Gaussian center prediction to
the normal field by propagating local tangent-plane depth hypotheses to
neighboring camera rays and weighting them by chained normal confidence and
cross-view depth reprojection confidence.
Multi-view matching then refines the surface-aligned depth candidates.

\paragraph{Normal and reprojection confidence.}

\begin{wrapfigure}{r}{0.42\linewidth}
    \vspace{-0.8\baselineskip}
    \centering
    \includegraphics[width=\linewidth]{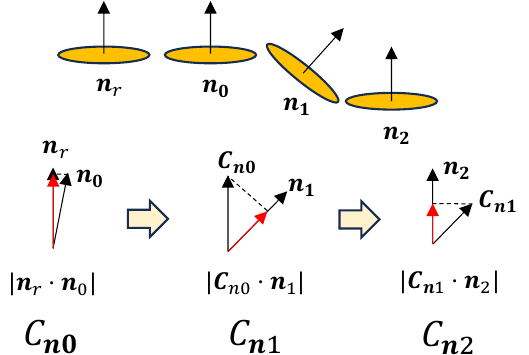}
    \caption{\textbf{Illustration of Chained Normal Confidence.}}
    \label{fig:chained_normal_confidence}
    \vspace{-0.8\baselineskip}
\end{wrapfigure}

Fig.~\ref{fig:chained_normal_confidence} illustrates the construction. For each
target pixel $p$, we collect supports
$q_r=p+r\boldsymbol\delta$ along the eight
horizontal, vertical, and diagonal directions at radii $r\in\{1,2\}$. With
$q_t=p+t\boldsymbol\delta$, the chained normal confidence along the resulting
straight path is
\begin{equation}
    c^{n}_{q_r\rightarrow p}
    = \prod_{t=1}^{r}
    \left[(\mathbf{n}_{q_{t-1}})^\top
    \mathbf{n}_{q_t}\right]_{+}
    \prod_{t=1}^{r}m_{q_t},
    \label{eq:normal_chain_confidence}
\end{equation}
where $[\cdot]_{+}$ clamps adjacent-normal agreement to $[0,1]$, and $m$ masks
invalid path elements. Links crossing a depth discontinuity or producing an
invalid plane--ray intersection are rejected, and a rejected near link blocks
farther supports along the same direction.

Chained normal confidence measures path-wise propagation validity, but it does
not assess the cross-view consistency of the supporting depth. We project each
propagated 3D point from reference view $r$ into a neighboring view $t$. We
then sample and back-project its coarse depth to compute the forward--backward
pixel error $e_{r\leftrightarrow t}$. The corresponding reprojection confidence
is
\begin{equation}
    c_{r\leftrightarrow t}^{\mathrm{repr}}(\mathbf{p}_r)
    =
    \begin{cases}
        \exp\!\left(-e_{r\leftrightarrow t}(\mathbf{p}_r)/
        \tau_{\mathrm{repr}}\right),
        & e_{r\leftrightarrow t}(\mathbf{p}_r)
          \leq\epsilon_{\mathrm{repr}},\\
        0, & \text{otherwise}.
    \end{cases}
    \label{eq:multiview_reprojection_confidence}
\end{equation}
Invalid projections receive zero confidence. We take the maximum over the
selected neighboring views. Because the backward projection uses an
independently predicted source-view depth, the error measures cross-view
surface agreement. The voting weight for each propagated hypothesis is the
product of its chained normal and depth reprojection confidences.

\paragraph{Tangent-Plane Depth Propagation.}

For each valid support $q$, its coarse depth $d_q$ and predicted normal
$\mathbf{n}_q$ define a local tangent plane through
$d_q\mathbf{r}_q$, where
$\mathbf{r}_x=\mathbf{K}^{-1}\widetilde{\mathbf{x}}$ is the camera ray at
pixel $x$.
Intersecting this plane with the target ray $\mathbf{r}_p$ propagates the local surface geometry from $q$ to $p$, yielding a surface-aligned inverse-depth hypothesis
\begin{equation}
    \rho_{q\rightarrow p} = \rho_q
    \frac{(\mathbf{n}_q)^\top\mathbf{r}_p}
         {(\mathbf{n}_q)^\top\mathbf{r}_q},
    \qquad \rho=\frac{1}{d}.
    \label{eq:propagated_depth}
\end{equation}
Together with the coarse inverse depth, the valid propagated hypotheses bound
a local range. We uniformly sample $K$ candidates from this range. Each
hypothesis casts a linearly interpolated vote weighted by its combined
confidence, while the coarse depth contributes an additional vote. The
accumulated votes define the propagation prior and support over the candidate
domain.

\paragraph{Depth hypothesis validation and refinement.}

We use a feature pyramid network (FPN)~\citep{8099589}
to construct fine-scale features for each input view.
Following the cost-volume construction in our multi-view encoder, we warp
source-view features at each candidate depth and aggregate their group-wise
correlations into a local matching volume. A lightweight 3D CNN combines this
multi-view evidence with the propagation prior to predict a residual depth
and update the coarse depth.

\subsection{Loss Functions}
\label{sec:loss_functions}

The entire training is divided into two stages. We first pretrain the model on the large-scale
RE10K~\citep{zhou2018stereo} dataset to learn generalizable appearance and geometry priors.
The pretraining objective is
\begin{equation}
    \mathcal{L}_{\mathrm{pre}}
    = \mathcal{L}_{\mathrm{mse}}
    + \lambda_{\mathrm{lpips}}\mathcal{L}_{\mathrm{lpips}}
    + \lambda_{\mathrm{normal}}\mathcal{L}_{\mathrm{normal}},
    \label{eq:pretraining_objective}
\end{equation}
where $\mathcal{L}_{\mathrm{mse}}$ is the mean squared error loss,
$\mathcal{L}_{\mathrm{lpips}}$ is the perceptual similarity
loss~\citep{zhang2018perceptual}, and
$\mathcal{L}_{\mathrm{normal}}$ is defined in
Sec.~\ref{sec:normal_supervision}. The weight $\lambda_{\mathrm{lpips}}$ is
set to 0.05, and $\lambda_{\mathrm{normal}}$ is set to 0.01.

We then perform a short fine-tuning stage on the DTU~\citep{jensen2014large} training set to adapt the
model to the scene scale of DTU. We also use the ground-truth depth to compute
an $L_1$ depth loss. The fine-tuning loss is $\mathcal{L}_{\mathrm{fine}} = \mathcal{L}_{\mathrm{pre}} + \mathcal{L}_{\mathrm{depth}}$.

\section{Experiments}
\label{sec:experiments}
\definecolor{rankfirst}{RGB}{255,166,166}
\definecolor{ranksecond}{RGB}{255,210,166}
\definecolor{rankthird}{RGB}{255,247,187}
\newcommand{\bestcell}[1]{\cellcolor{rankfirst}#1}
\newcommand{\secondcell}[1]{\cellcolor{ranksecond}#1}
\newcommand{\thirdcell}[1]{\cellcolor{rankthird}#1}
\DeclareRobustCommand{\ranklegend}[2]{%
    \begingroup
    \setlength{\fboxsep}{2pt}%
    \colorbox{#1}{#2}%
    \endgroup
}
\DeclareRobustCommand{\bestlegend}{\ranklegend{rankfirst}{best}}
\DeclareRobustCommand{\secondlegend}{\ranklegend{ranksecond}{second-best}}
\DeclareRobustCommand{\thirdlegend}{\ranklegend{rankthird}{third-best}}

\subsection{Experimental Setup}
\label{sec:experimental_setup}

\paragraph{Datasets.}
RealEstate10K (RE10K)~\citep{zhou2018stereo} is a
large-scale real-world video dataset collected from YouTube. It contains
diverse indoor and outdoor scenes, with 67,477 training scenes and 7,289
testing scenes. We use the RE10K training set for large-scale pretraining at a
resolution of $256\times256$. DTU~\citep{jensen2014large} is a calibrated,
object-centric multi-view stereo benchmark with ground-truth geometry. We use
its training scenes for fine-tuning and evaluate surface reconstruction on its
testing scenes. We also provide cross-dataset generalization on
ETH3D~\citep{schoeps2017cvpr} and BlendedMVS~\citep{yao2020blendedmvs}.

\begin{table}[H]
    \centering
    \setlength{\belowcaptionskip}{2pt}
    \caption{Quantitative results on DTU with 3 views setting (large overlap).
    The subscript ``ft'' denotes fine-tuning under the same setting as ours. Background colors
    indicate the \bestlegend, \secondlegend, and \thirdlegend ~results.}
    \label{tab:dtu_surface_reconstruction}
    \resizebox{\linewidth}{!}{%
    \begin{tabular}{@{}l*{16}{c}c@{}}
        \toprule
        Method & 24 & 37 & 40 & 55 & 63 & 65 & 69 & 83 & 97 & 105 & 106 & 110 & 114 & 118 & 122 & Mean & Time \\
        \midrule
        COLMAP~\citep{10.1007/978-3-319-46487-9_31}
            & 0.90 & 2.89 & 1.63 & 1.08 & 2.18 & 1.94 & 1.61 & 1.30
            & 2.34 & 1.28 & 1.10 & 1.42 & 0.76 & 1.17 & 1.14 & 1.52 & 1 min \\
        TransMVSNet~\citep{ding2022transmvsnet}
            & 1.07 & 3.14 & 2.39 & 1.30 & 1.35 & 1.61 & 0.73 & 1.60
            & 1.15 & 0.94 & 1.34 & \secondcell{0.46} & 0.60 & 1.20 & 1.46 & 1.36 & 0.4 s \\
        MonoMVSNet~\citep{monomvsnet}
            & \bestcell{0.66} & \thirdcell{1.95} & \thirdcell{1.33} & 1.01
            & 1.69 & 1.95 & 1.45 & 1.48 & 1.28 & 1.65 & 1.04
            & 0.51 & 0.55 & 1.34 & 1.21 & 1.27 & 0.3 s \\
        \midrule[1.2pt]
        2DGS~\citep{Huang2DGS2024}
            & 3.14 & 3.79 & 2.31 & 1.51 & 5.34 & 2.22 & 1.85 & 2.79
            & 3.62 & 1.63 & 3.05 & 4.11 & 1.05 & 3.35 & 2.44 & 2.81 & 15 min \\
        GOF~\citep{Yu2024GOF}
            & 3.27 & 5.05 & 2.77 & 2.04 & 3.84 & 2.61 & 2.23 & 2.65
            & 3.30 & 1.65 & 2.58 & 4.44 & 1.16 & 2.29 & 2.39 & 2.82 & 25 min \\
        PGSR~\citep{10747190}
            & 3.36 & 3.28 & 2.75 & 1.27 & 5.15 & 1.84 & 0.88 & 1.79
            & 3.49 & 1.19 & 1.86 & 1.11 & 0.61 & 1.09 & 1.52 & 2.08 & 50 min \\
        Gaussian Surfel~\citep{Dai2024GaussianSurfels}
            & 1.71 & 3.21 & 2.50 & 1.59 & 3.25 & 2.72 & 1.85 & 3.36
            & 2.57 & 2.00 & 2.45 & 2.50 & 1.22 & 1.71 & 2.08 & 2.31 & 8 min \\
        Sparse2DGS~\citep{11095032}
            & 1.05 & 2.35 & 1.38 & \thirdcell{0.83} & 1.37
            & 1.45 & 0.84 & \thirdcell{1.16} & 1.43
            & 0.74 & 0.85 & 0.84
            & 0.57 & 0.95 & 1.01
            & 1.12 & 10 min \\
        FatesGS~\citep{huang2025fatesgs}
            & \secondcell{0.67} & \secondcell{1.94} & \bestcell{1.17} & \secondcell{0.77} & 1.28 & 1.23 & \thirdcell{0.63} & \secondcell{1.05}
            & \bestcell{0.98} & \secondcell{0.69} & \secondcell{0.75} & 0.48 & \secondcell{0.41} & \secondcell{0.78} & \secondcell{0.90} & \thirdcell{0.92} & 14 min \\
        SparseSurf~\citep{gu2026sparsesurf}
            & \thirdcell{0.72} & \bestcell{1.61} & \bestcell{1.17}
            & \bestcell{0.72} & \thirdcell{1.11} & \bestcell{1.13}
            & \bestcell{0.57} & 1.30 & 1.20 & \bestcell{0.67}
            & \bestcell{0.70} & \bestcell{0.45} & \bestcell{0.36}
            & \bestcell{0.70} & \bestcell{0.87} & \bestcell{0.89} & 16 min \\
        \midrule[1.2pt]
        VolRecon~\citep{Ren_2023_CVPR}
            & 1.20 & 2.59 & 1.56 & 1.08 & 1.43 & 1.92 & 1.11 & 1.48
            & 1.42 & 1.05 & 1.19 & 1.38 & 0.74 & 1.23 & 1.27 & 1.38 & 70 s \\
        ReTR~\citep{liang2023retr}
            & 1.04 & 2.32 & 1.47 & 0.96 & 1.21 & 1.52
            & 0.88 & 1.35 & 1.28 & 0.86 & 1.07 & 0.77 & 0.58
            & 1.05 & 1.11 & 1.16 & 90 s \\
        UFORecon~\citep{na2024uforecon}
            & 0.77 & 2.06 & 1.44 & 0.86
            & \secondcell{1.09} & \secondcell{1.15} & 0.74
            & 1.22 & \thirdcell{1.12} & \secondcell{0.69}
            & 0.87 & 0.59 & 0.56
            & 0.90 & 1.01 & 1.00 & 120 s \\
        \midrule[1.2pt]
        MeshSplat$_{\mathrm{ft}}$~\citep{chang2026meshsplat}
            & 2.44 & 3.50 & 2.70 & 1.45 & 2.13 & 1.88 & 2.29 & 1.78
            & 2.69 & 1.43 & 1.84 & 1.70 & 1.57 & 1.80 & 1.68 & 2.06 & 1 s \\
        DepthSplat$_{\mathrm{ft}}$~\citep{xu2024depthsplat}
            & 1.36 & 2.25 & 1.43 & 0.88 & 1.74 & 1.41 & 0.96 & 1.64
            & 1.45 & 0.91 & 1.06 & 1.07 & 0.72 & 1.09 & 1.18 & 1.28 & 0.5 s \\
        IDESplat$_{\mathrm{ft}}$~\citep{Long_2026_CVPR}
            & 1.32 & 3.27 & 1.60 & 0.89 & 2.31 & 1.57 & 0.94 & 1.81
            & 1.33 & 1.15 & 1.05 & 0.99 & 0.70 & 1.00 & 1.17 & 1.41 & 0.9 s \\
        SurfSplat$_{\mathrm{ft}}$~\citep{he2026surfsplat}
            & 1.60 & 3.45 & 1.66 & 1.01 & 1.60 & 1.98 & 1.09 & 1.40
            & 1.45 & 0.85 & 1.06 & 0.93 & 0.83 & 1.23 & 1.26 & 1.43 & 0.5 s \\
        Ours
            & 0.74 & 1.96 & \secondcell{1.21}
            & \thirdcell{0.83} & \bestcell{1.03} & \thirdcell{1.16}
            & \secondcell{0.63} & \bestcell{0.97} & \secondcell{1.10}
            & \thirdcell{0.71} & \thirdcell{0.81} & \thirdcell{0.47} & \thirdcell{0.44}
            & \thirdcell{0.85} & \thirdcell{0.96} & \secondcell{0.92} & 0.6 s \\
        \bottomrule
    \end{tabular}%
    }
\end{table}

\begin{figure}[H]
    \centering
    \includegraphics[width=\linewidth]{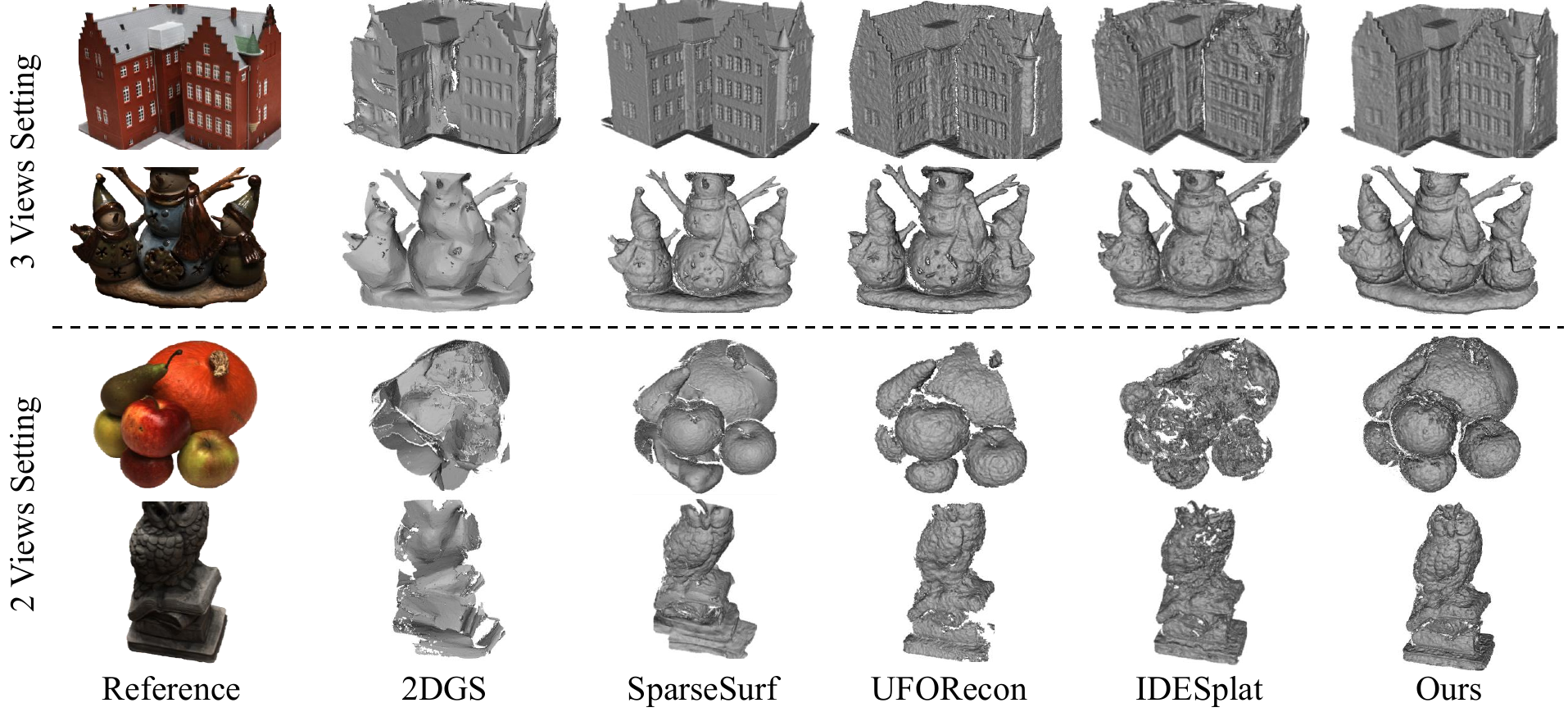}
    \caption{\textbf{Qualitative surface reconstruction results on DTU with
    3 views (large overlap) and 2 views (little overlap) sparse setting.}
    }
    \label{fig:main_results}
\end{figure}

\paragraph{Evaluation Metrics.}
We report the Chamfer distance (CD, in millimeters) between points sampled
from the reconstructed mesh and the ground-truth point cloud. We also report
per-scene optimization time for optimization-based methods and network
inference time for feed-forward methods.
For normal prediction, we report the mean angular error
(MAE, in degrees) between predicted normals and reference normals derived from
ground-truth depth maps. To assess depth prediction, we report the absolute relative depth
error (AbsRel) and the mean absolute depth error (AbsDiff).

\paragraph{Implementation Details.}
We pretrain CoSplat on RE10K for 300k iterations with a batch size of 4 on a
single NVIDIA A100 (40GB) GPU, then fine-tune it for 10k iterations on the DTU
training set. All feed-forward GS methods use the same $512\times640$ input resolution,
mesh extraction procedure, and evaluation pipeline.
We extract meshes using TSDF fusion
with a voxel size of 0.004, an SDF truncation distance of 0.02, and a depth
truncation distance of 5.0. For the remaining methods, we retain their official
procedure, and evaluation pipelines provided in their official implementations.
Since all feed-forward GS baselines are pretrained on RE10K,
the substantial scene-scale discrepancy between RE10K and DTU can lead to
significant depth-scale errors when these models are directly transferred to DTU.
For a fair comparison, we report their results after fine-tuning
under the same setting as our method and,
where applicable, their zero-shot results on DTU with
range-rescaled depth residuals.
Appendix~\ref{app:baselines} provides additional details.

\subsection{Main Results}
\label{sec:surface_reconstruction_evaluation}

\textbf{Surface Reconstruction.}
Table~\ref{tab:dtu_surface_reconstruction} compares sparse-view surface
reconstruction on DTU across MVS-based, optimization-based GS, implicit, and
feed-forward GS methods. CoSplat obtains a mean CD of 0.92.
Compared with the per-view optimization method SparseSurf, CoSplat remains
within 0.03 while avoiding its 16-minute per-scene optimization.
CoSplat attains a lower mean CD than the implicit
baselines while reducing inference time from 120~s to 0.6~s.
Table~\ref{tab:dtu_two_view_reconstruction} evaluates reconstruction using two
views with little overlap. Optimization-based
methods such as SparseSurf rely on COLMAP dense point cloud initialization.
CoSplat avoids this dependency and reduces mean CD by 0.43.

\begin{table}[t]
    \centering
    \setlength{\belowcaptionskip}{2pt}
    \caption{Quantitative results on DTU with 2 views setting (little overlap).
    The subscript ``ft'' denotes fine-tuning under the same setting as ours.
    Background colors indicate the \bestlegend,
    \secondlegend, and \thirdlegend ~results.}
    \label{tab:dtu_two_view_reconstruction}
    \resizebox{\linewidth}{!}{%
    \begin{tabular}{@{}l*{16}{c}@{}}
        \toprule
        Method & 24 & 37 & 40 & 55 & 63 & 65 & 69 & 83 & 97 & 105 & 106 & 110 & 114 & 118 & 122 & Mean \\
        \midrule
        2DGS~\citep{Huang2DGS2024}
            & 7.11 & 8.65 & 6.53 & 3.29 & 12.86 & 5.64 & 6.08 & 13.46
            & 5.48 & 7.57 & 4.31 & 6.63 & 3.68 & 6.53 & 6.20 & 6.93 \\
        Sparse2DGS~\citep{11095032}
            & 2.29 & 3.67 & 2.59 & 1.51 & 2.31 & 2.30 & 1.56
            & \secondcell{1.49} & 2.82 & 1.49 & 1.81 & 2.10
            & \thirdcell{0.72} & 2.01 & 1.34 & 2.00 \\
        FatesGS~\citep{huang2025fatesgs}
            & 1.97 & 3.42 & 2.38 & \bestcell{1.04} & 4.96 & 1.84 & 1.45 & 4.67
            & 2.96 & 2.88 & 1.87 & 2.27 & 1.45 & \thirdcell{1.48} & 1.30 & 2.40 \\
        SparseSurf~\citep{gu2026sparsesurf}
            & 2.16 & 4.74 & \secondcell{1.70} & \secondcell{1.13} & 2.31
            & \bestcell{1.62} & \bestcell{1.07} & 3.25 & 1.98
            & \thirdcell{1.47} & \thirdcell{1.75} & \secondcell{0.99}
            & \bestcell{0.64} & \bestcell{1.41} & 1.84 & 1.87 \\
        UFORecon~\citep{na2024uforecon}
            & 2.11 & \secondcell{2.99} & \bestcell{1.62} & 1.79
            & \secondcell{1.88} & 1.94 & 1.57 & 1.69 & \bestcell{1.66}
            & \thirdcell{1.47} & 2.09 & 1.35 & 0.92 & 2.20 & 1.63
            & \thirdcell{1.79} \\
        MeshSplat$_{\mathrm{ft}}$~\citep{chang2026meshsplat}
            & 3.08 & 4.85 & 3.00 & 2.02 & 3.32 & 2.82 & 2.49 & 2.46
            & 3.01 & 2.38 & 2.54 & 2.67 & 1.87 & 2.79 & 1.99 & 2.75 \\
        DepthSplat$_{\mathrm{ft}}$~\citep{xu2024depthsplat}
            & \thirdcell{1.93} & \thirdcell{3.04} & 2.19 & 1.89
            & \thirdcell{2.09} & 2.28 & 1.74 & 1.91 & 2.18 & 1.56
            & 2.14 & \thirdcell{1.25} & 1.37 & 2.00 & 1.73 & 1.95 \\
        SurfSplat$_{\mathrm{ft}}$~\citep{he2026surfsplat}
            & 2.08 & 4.79 & 1.97 & 1.82 & 2.10 & \secondcell{1.68}
            & 1.33 & \thirdcell{1.59} & 2.20 & \secondcell{1.27}
            & 1.80 & 1.48 & 0.88 & 1.81 & \thirdcell{1.23} & 1.87 \\
        IDESplat$_{\mathrm{ft}}$~\citep{Long_2026_CVPR}
            & \secondcell{1.87} & 3.83 & 1.85 & 1.37 & 2.36
            & \thirdcell{1.69} & \secondcell{1.14} & 2.33 & \thirdcell{1.76}
            & 1.74 & \secondcell{1.57} & 1.36 & \secondcell{0.70}
            & 1.60 & \bestcell{1.14} & \secondcell{1.75} \\
        Ours
            & \bestcell{1.57} & \bestcell{2.30} & \thirdcell{1.82}
            & \thirdcell{1.31} & \bestcell{1.68} & 1.76
            & \thirdcell{1.17} & \bestcell{1.39} & \secondcell{1.71}
            & \bestcell{1.21} & \bestcell{1.48} & \bestcell{0.80}
            & 0.79 & \secondcell{1.46} & \secondcell{1.22}
            & \bestcell{1.44} \\
        \bottomrule
    \end{tabular}%
    }
\end{table}

\begin{figure}[t]
    \centering
    \includegraphics[width=\linewidth]{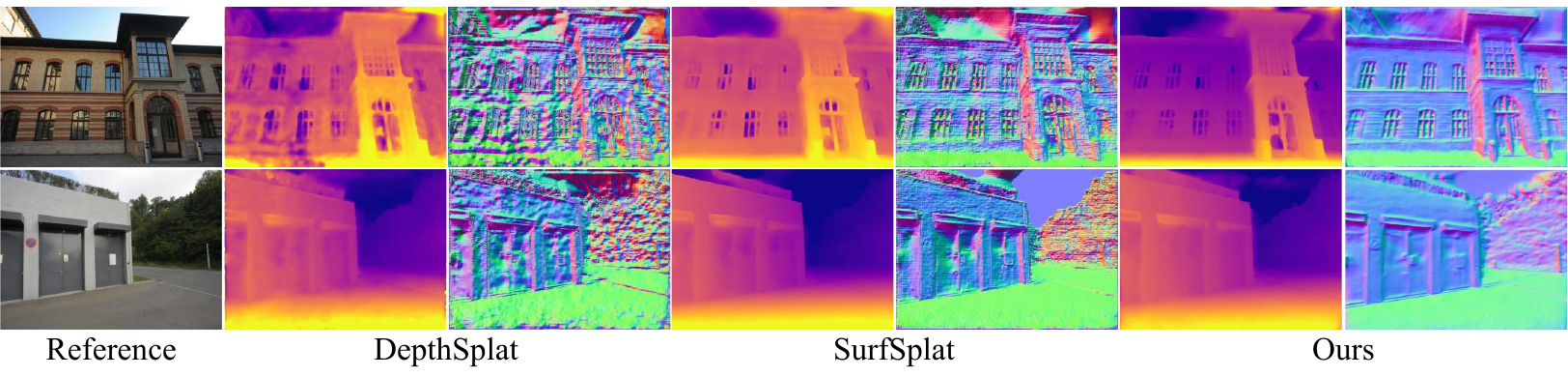}
    \caption{\textbf{Qualitative comparison of zero-shot depth and normal predictions on ETH3D.}}
    \label{fig:eth3d_depth_normal}
\end{figure}

\begin{figure}[H]
    \centering
    \begin{minipage}{\linewidth}
        \centering
        \setlength{\belowcaptionskip}{2pt}
        \captionof{table}{Quantitative comparison of zero-shot results on DTU
        with 3 views setting. $^{*}$ denotes results with range-rescaled
        depth residuals.}
        \label{tab:dtu_zero_shot}
    \end{minipage}
    \begin{minipage}[t]{0.49\linewidth}
        \vspace{0pt}
        \centering
        \scriptsize
        \setlength{\tabcolsep}{3pt}
        \renewcommand{\arraystretch}{1.05}
        \resizebox{\linewidth}{!}{%
        \begin{tabular}{@{}lccc@{}}
            \toprule
            Method & Accuracy & Completion & CD \\
            \midrule
            MVSplat~\citep{chen2024mvsplat} & 2.72 & 4.20 & 3.46 \\
            MeshSplat$^{*}$~\citep{chang2026meshsplat} & 2.98 & 3.90 & 3.44 \\
            DepthSplat$^{*}$~\citep{xu2024depthsplat} & 1.36 & 2.08 & 1.72 \\
            SurfSplat$^{*}$~\citep{he2026surfsplat} & 1.34 & 2.10 & 1.72 \\
            IDESplat~\citep{Long_2026_CVPR} & 1.89 & 2.77 & 2.33 \\
            Ours & \textbf{0.87} & \textbf{1.92} & \textbf{1.39} \\
            \bottomrule
        \end{tabular}
        }
    \end{minipage}\hfill
    \begin{minipage}[t]{0.49\linewidth}
        \vspace{0pt}
        \centering
        \includegraphics[width=\linewidth]{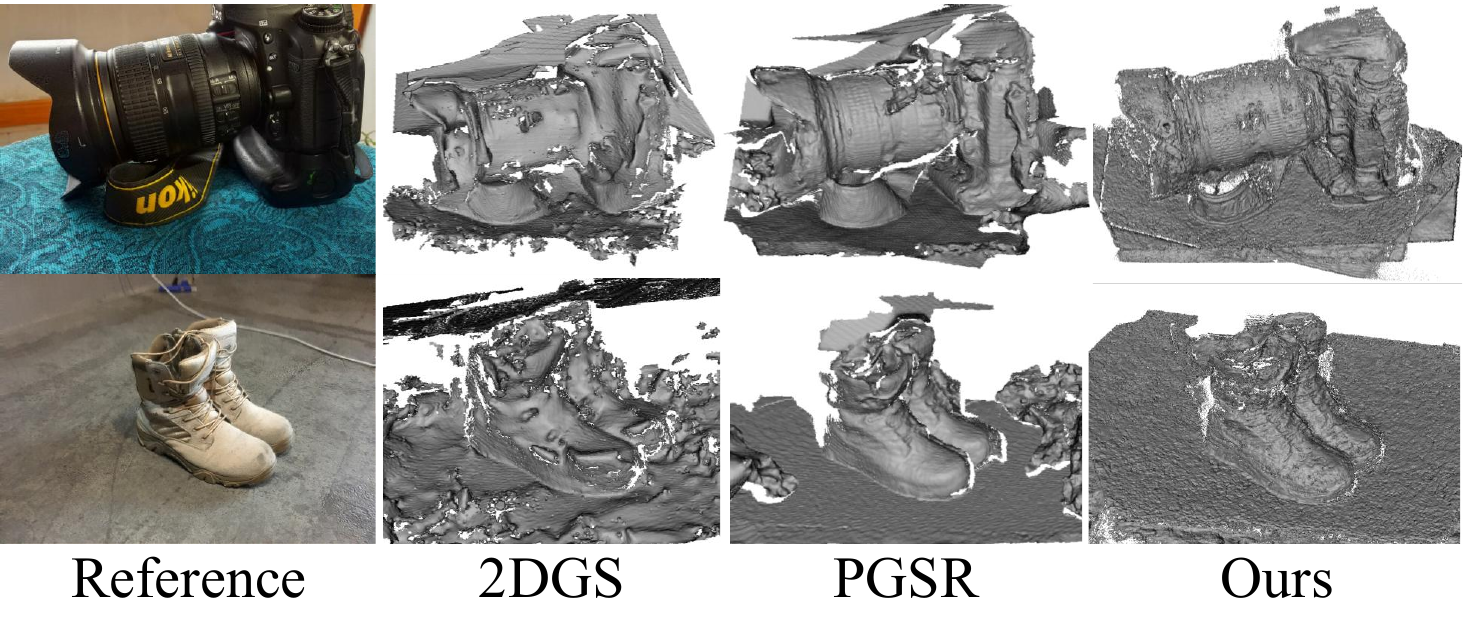}
    \end{minipage}
    \caption{\textbf{Qualitative comparison of zero-shot surface reconstruction on BlendedMVS.}}
    \label{fig:cross_dataset_qualitative}
\end{figure}

\textbf{Cross-Dataset Generalization.}
We evaluate the RE10K-pretrained model directly on DTU,
BlendedMVS, and ETH3D without target-dataset fine-tuning.
On DTU, our method achieves the lowest CD among
the compared feed-forward Gaussian methods (Table~\ref{tab:dtu_zero_shot}).
Figure~\ref{fig:cross_dataset_qualitative} shows qualitative surface
reconstruction results on BlendedMVS, while Figure~\ref{fig:eth3d_depth_normal} compares depth and normal predictions on ETH3D.
To further evaluate CoSplat's geometric accuracy, we report
depth and normal errors on BlendedMVS and depth errors on ETH3D in
Table~\ref{tab:blendedmvs_eth3d_zero_shot}.
These results demonstrate consistent transfer across datasets with different scene distributions.
Appendix~\ref{app:baselines} reports both the original and range-rescaled zero-shot results.

\begin{table}[H]
    \centering
    \setlength{\belowcaptionskip}{2pt}
    \caption{Quantitative Comparisons of Zero-Shot on BlendedMVS and ETH3D.}
    \label{tab:blendedmvs_eth3d_zero_shot}
    \begin{tabular}{@{}lcccc@{}}
        \toprule
        & \multicolumn{2}{c}{BlendedMVS} & \multicolumn{2}{c}{ETH3D} \\
        \cmidrule(lr){2-3}\cmidrule(l){4-5}
        \raisebox{0.8em}[0pt][0pt]{Method}
            & AbsRel $\downarrow$ & Normal MAE ($^\circ$) $\downarrow$
            & AbsRel $\downarrow$ & AbsDiff (m) $\downarrow$ \\
        \midrule
        MVSplat~\citep{chen2024mvsplat}   & 0.0651 & 35.70 & 0.326 & 1.643 \\
        MeshSplat~\citep{chang2026meshsplat} & 0.0653 & 34.91 & 0.220 & 1.196 \\
        DepthSplat~\citep{xu2024depthsplat} & 0.0593 & 35.51 & 0.121 & 0.554 \\
        SurfSplat~\citep{he2026surfsplat} & 0.0602 & 34.63 & 0.078 & 0.392 \\
        IDESplat~\citep{Long_2026_CVPR}  & 0.1180 & 42.79 & 0.073 & 0.377 \\
        Ours & \textbf{0.0490} & \textbf{31.14} & \textbf{0.064} & \textbf{0.358} \\
        \bottomrule
    \end{tabular}
\end{table}

\subsection{Ablation Study}
\label{sec:ablation_studies}

\paragraph{Effects of Main Strategies.}
We ablate the two main strategies of CoSplat: GCNS and TDP.
Base denotes the original DepthSplat architecture trained from scratch
using our training strategy, rather than its official configuration of 600K
steps with a batch size of 8.
Table~\ref{tab:main_component_ablation} shows that replacing Gaussian primitives with surfels increases the CD, a degradation consistent with surfel orientations remaining underconstrained. GCNS indirectly improves depth prediction via rendering signals, while TDP cannot effectively refine depth without accurate normals. Combining the two therefore yields the best performance.

\begin{figure}[H]
    \centering
    \includegraphics[width=\linewidth]{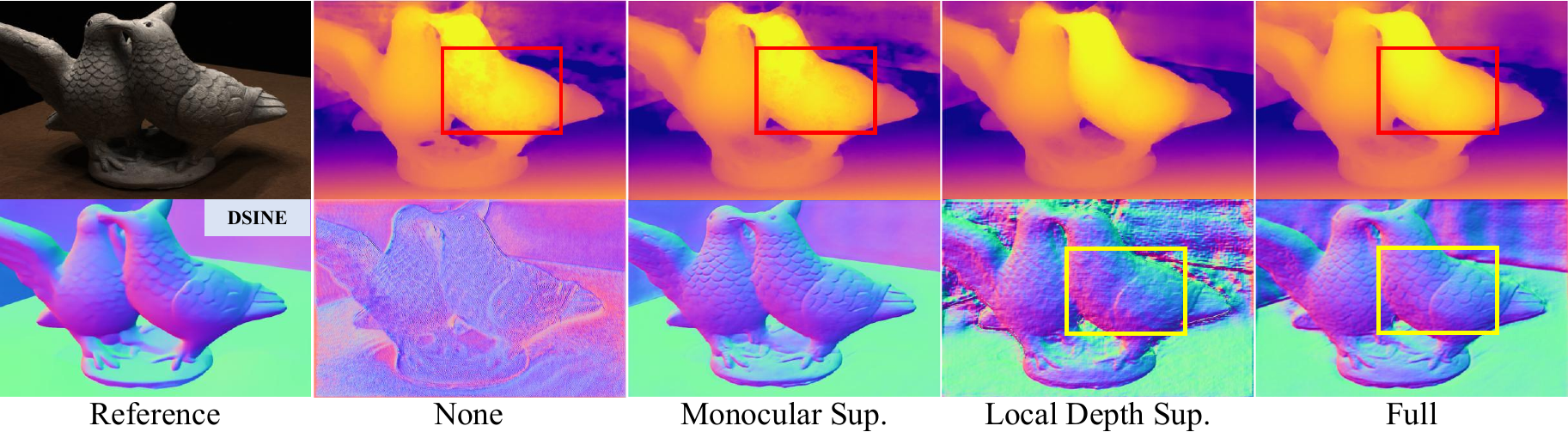}
    \caption{\textbf{Qualitative comparison of depth and normal predictions
    under different normal supervision strategies.} Sup. denotes supervision.}
    \label{fig:normal_supervision_ablation}
\end{figure}

\paragraph{Normal Supervision Strategy.}
Under the complete CoSplat setting,
Table~\ref{tab:normal_supervision_ablation} compares the direct use of monocular
normals with our learned normal predictors trained under different supervision schemes.
Directly using DSINE outputs as normals improves orientation, but they remain
insufficiently adapted to the recovered multi-view geometry. Monocular and
local depth supervision each outperform the setting without normal
supervision, yet their naive combination reaches a normal MAE of
$26.15^\circ$ while degrading CD to 1.42, worse than either cue alone.
And GCNS achieves the best normal MAE of $22.94^\circ$ and CD of
0.92. This result is consistent with a conflict between
full-field targets with different local orientation bases.
Figure~\ref{fig:normal_supervision_ablation} shows the qualitative effect.

\begin{figure}[H]
    \centering
    \begin{minipage}[t]{0.425\linewidth}
        \vspace{0pt}
        \centering
        \small
        \setlength{\belowcaptionskip}{2pt}
        \captionof{table}{Main-strategy ablation on DTU.}
        \label{tab:main_component_ablation}
        \setlength{\tabcolsep}{3pt}
        \resizebox{\linewidth}{!}{%
        \begin{tabular}{@{}cccccc@{}}
            \toprule
            Base & 2DGS & GCNS & TDP & CD  $\downarrow$ \\
            \midrule
            \checkmark & & & & 1.55 \\
            \checkmark & \checkmark & & & 1.82 \\
            \checkmark & \checkmark & \checkmark & & 1.23 \\
            \checkmark & \checkmark & & \checkmark & 1.49 \\
            \checkmark & \checkmark & \checkmark & \checkmark & \textbf{0.92} \\
            \bottomrule
        \end{tabular}%
        }
    \end{minipage}\hfill
    \begin{minipage}[t]{0.545\linewidth}
        \vspace{0pt}
        \centering
        \small
        \setlength{\belowcaptionskip}{2pt}
        \captionof{table}{Normal-supervision ablation on DTU.}
        \label{tab:normal_supervision_ablation}
        \setlength{\tabcolsep}{3pt}
        \resizebox{\linewidth}{!}{%
        \begin{tabular}{@{}lcc@{}}
            \toprule
            Normal strategy & Normal MAE ($^\circ$) $\downarrow$ & CD  $\downarrow$ \\
            \midrule
            None & 52.94 & 1.49 \\
            DSINE direct & 25.00 & 1.22 \\
            Monocular supervision & 27.56 & 1.24 \\
            Local depth supervision & 26.67 & 1.17 \\
            Naive joint supervision & 26.15 & 1.42 \\
            GCNS (Ours) & \textbf{22.94} & \textbf{0.92} \\
            \bottomrule
        \end{tabular}%
        }
    \end{minipage}
\end{figure}

\begin{table}[H]
    \centering
    \small
    \setlength{\tabcolsep}{3.5pt}
    \caption{Normal supervision weight ablation on DTU.}
    \label{tab:normal_weight_sensitivity}
    \begin{tabular*}{0.9\linewidth}{@{\extracolsep{\fill}}l*{7}{c}@{}}
        \toprule
        Setting & Local depth only & $r=0.1$ & $r=0.3$ & $r=1$
            & $r=3$ & $r=10$ & Monocular only \\
        \midrule
        Mean CD (mm) $\downarrow$ & 1.31 & 1.36 & 1.40 & 1.46
            & 1.41 & 1.39 & 1.30 \\
        \bottomrule
    \end{tabular*}
\end{table}

To examine whether conflicting normal targets account for
the degradation under naive joint supervision, we vary the ratio
$r=w_{\mathrm{mono}}/w_{\mathrm{depth}}$ while keeping the total weight of
the two normal losses fixed. For each setting, we initialize from the same
Base + 2DGS checkpoint pretrained on RE10K with the normal module left
untrained and fine-tune on DTU for 10,000 iterations. As shown in
Table~\ref{tab:normal_weight_sensitivity}, the mean CD increases as $r$
approaches 1 from either side, indicating lower reconstruction accuracy
as the two supervision weights become more balanced. These results suggest
that the degradation is associated with conflicts between the two normal
supervision targets.

\paragraph{Tangent-Plane Depth Propagation.}
Table~\ref{tab:depth_propagation_design} summarizes the TDP
ablations. Similar to cascaded MVS and
IDESplat~\citep{gu2020cascade,Long_2026_CVPR}, we use an FPN to construct fine-stage
features as multi-view evidence. Unlike their fixed local search, TDP uses propagated
tangent-plane hypotheses to define a surface-adaptive candidate range that promotes
local surface continuity. Chained normal and reprojection confidences reject intra-view and cross-view
propagation errors, respectively, while multi-view matching further validates
the propagated depths. Combining them reduces CD from 1.09 to 0.92.

\begin{table}[H]
    \centering
    \small
    \setlength{\belowcaptionskip}{2pt}
    \caption{Ablation of Tangent-Plane Depth Propagation on DTU.}
    \label{tab:depth_propagation_design}
    \setlength{\tabcolsep}{3.5pt}
    \begin{tabular*}{0.80\linewidth}{@{\extracolsep{\fill}}lcccc@{}}
        \toprule
        Candidate domain & MV matching & Normal cons. &
        Reproj. cons. & CD  $\downarrow$ \\
        \midrule
        No refinement & & & & 1.23 \\
        Fixed local & \checkmark & & & 1.18 \\
        Propagated candidates & \checkmark & & & 1.09 \\
        Propagated candidates & & \checkmark & \checkmark & 1.21 \\
        Propagated candidates & \checkmark & \checkmark & & 1.03 \\
        Propagated candidates & \checkmark & & \checkmark & 1.04 \\
        Propagated candidates & \checkmark & \checkmark & \checkmark &
        \textbf{0.92} \\
        \bottomrule
    \end{tabular*}
\end{table}

\section{Conclusion}
\label{sec:conclusion}
We presented CoSplat, a generalizable feed-forward 2DGS framework for accurate
and efficient surface reconstruction. GCNS calibrates the monocular normal prior to the
geometry-derived base and preserves its angular residual to learn reliable surfel
orientations, which guide TDP to refine surfel
positions. Experiments on DTU show that CoSplat achieves state-of-the-art surface reconstruction accuracy among
feed-forward Gaussian methods while retaining efficient inference, highlighting
the importance of jointly constraining surfel orientation and position.
Zero-shot evaluations on DTU, BlendedMVS, and ETH3D further demonstrate strong cross-dataset generalization.

\paragraph{Limitations.}
Despite its improvements in surface reconstruction accuracy
over representative baselines, CoSplat still has certain limitations.
Although CoSplat builds upon DepthSplat, its novel-view synthesis performance
on RE10K remains below that of DepthSplat, as discussed in
Appendix~\ref{app:baselines}. Achieving both accurate surface reconstruction
and high-quality novel-view synthesis remains an important direction for
future research.

CoSplat also assumes known camera poses. With few input views and little
overlap, reliable correspondences can be scarce, making pose estimation
difficult. One direction for unposed reconstruction is to use a vision
foundation model to predict a local point cloud for each view. Robust
point cloud registration~\citep{zhang2026mac1to} could then provide initial
relative poses for joint refinement of camera poses and surface geometry.

\clearpage
\subsection*{AI use statement}

We used generative AI tools to assist with manuscript preparation and software
development. For the manuscript, these tools were used for text translation
and language refinement to improve readability and maintain logical clarity
across sections. The overall conception, organization, and substantive writing of the
paper were carried out by the authors, who reviewed and approved every
AI-assisted revision. We also used generative AI to improve coding efficiency
by assisting with the implementation and analysis of specific software
functions. Generative AI did not contribute to the research conception,
methodology, or experimental design. All ideas, experiments, and scientific
analyses were developed and conducted by the authors. All AI-assisted text and
code were reviewed and verified by the authors. The authors take full
responsibility for the manuscript, including any text generated or edited with
AI assistance. We reviewed all AI-assisted content for accuracy and ensured
that it complies with applicable ethical standards and neither constitutes nor
facilitates plagiarism or other scientific misconduct.

\subsubsection*{Acknowledgments}

This work is supported in part by the National Natural Science Foundation of China under Grant Nos. 62372377 and 62676048.

\bibliography{iclr2027_conference}

@inproceedings{mildenhall2020nerf,
  title={NeRF: Representing Scenes as Neural Radiance Fields for View Synthesis},
  author={Ben Mildenhall and Pratul P. Srinivasan and Matthew Tancik and Jonathan T. Barron and Ravi Ramamoorthi and Ren Ng},
  year={2020},
  booktitle={ECCV},
}

@inproceedings{yariv2021volume,
  title={Volume rendering of neural implicit surfaces},
  author={Yariv, Lior and Gu, Jiatao and Kasten, Yoni and Lipman, Yaron},
  booktitle={Thirty-Fifth Conference on Neural Information Processing Systems},
  year={2021}
}

@article{wang2021neus,
  title={Neus: Learning neural implicit surfaces by volume rendering for multi-view reconstruction},
  author={Wang, Peng and Liu, Lingjie and Liu, Yuan and Theobalt, Christian and Komura, Taku and Wang, Wenping},
  journal={arXiv preprint arXiv:2106.10689},
  year={2021}
}

@Article{kerbl3Dgaussians,
      author       = {Kerbl, Bernhard and Kopanas, Georgios and Leimk{\"u}hler, Thomas and Drettakis, George},
      title        = {3D Gaussian Splatting for Real-Time Radiance Field Rendering},
      journal      = {ACM Transactions on Graphics},
      number       = {4},
      volume       = {42},
      month        = {July},
      year         = {2023},
      url          = {https://repo-sam.inria.fr/fungraph/3d-gaussian-splatting/}
}

@inproceedings{Huang2DGS2024,
    title={2D Gaussian Splatting for Geometrically Accurate Radiance Fields},
    author={Huang, Binbin and Yu, Zehao and Chen, Anpei and Geiger, Andreas and Gao, Shenghua},
    publisher = {Association for Computing Machinery},
    booktitle = {SIGGRAPH 2024 Conference Papers},
    year      = {2024},
    doi       = {10.1145/3641519.3657428}
}

@article{guedon2023sugar,
  title={SuGaR: Surface-Aligned Gaussian Splatting for Efficient 3D Mesh Reconstruction and High-Quality Mesh Rendering},
  author={Gu{\'e}don, Antoine and Lepetit, Vincent},
  journal={CVPR},
  year={2024}
}

@ARTICLE{10747190,
  author={Chen, Danpeng and Li, Hai and Ye, Weicai and Wang, Yifan and Xie, Weijian and Zhai, Shangjin and Wang, Nan and Liu, Haomin and Bao, Hujun and Zhang, Guofeng},
  journal={IEEE Transactions on Visualization and Computer Graphics}, 
  title={PGSR: Planar-Based Gaussian Splatting for Efficient and High-Fidelity Surface Reconstruction}, 
  year={2025},
  volume={31},
  number={9},
  pages={6100-6111},
  doi={10.1109/TVCG.2024.3494046}}

@inproceedings{charatan23pixelsplat,
      title={pixelSplat: 3D Gaussian Splats from Image Pairs for Scalable Generalizable 3D Reconstruction},
      author={David Charatan and Sizhe Li and Andrea Tagliasacchi and Vincent Sitzmann},
      year={2024},
      booktitle={CVPR},
}

@inproceedings{chen2024mvsplat,
  title={Mvsplat: Efficient 3d gaussian splatting from sparse multi-view images},
  author={Chen, Yuedong and Xu, Haofei and Zheng, Chuanxia and Zhuang, Bohan and Pollefeys, Marc and Geiger, Andreas and Cham, Tat-Jen and Cai, Jianfei},
  booktitle={European conference on computer vision},
  pages={370--386},
  year={2024},
  organization={Springer}
}

@inproceedings{xu2024depthsplat,
      title   = {DepthSplat: Connecting Gaussian Splatting and Depth},
      author  = {Xu, Haofei and Peng, Songyou and Wang, Fangjinhua and Blum, Hermann and Barath, Daniel and Geiger, Andreas and Pollefeys, Marc},
      booktitle={CVPR},
      year={2025}
    }

@inproceedings{chang2026meshsplat,
  title={Meshsplat: Generalizable sparse-view surface reconstruction via gaussian splatting},
  author={Chang, Hanzhi and Zhu, Ruijie and Chang, Wenjie and Yu, Mulin and Liang, Yanzhe and Lu, Jiahao and Li, Zhuoyuan and Zhang, Tianzhu},
  booktitle={Proceedings of the AAAI Conference on Artificial Intelligence},
  volume={40},
  number={4},
  pages={2716--2724},
  year={2026}
}

@inproceedings{he2026surfsplat,
  title={SurfSplat: Conquering Feedforward 2D Gaussian Splatting with Surface Continuity Priors},
  author={Bing He and Jingnan Gao and Yunuo Chen and Ning Cao and Gang Chen and Zhengxue Cheng and Li Song and Wenjun Zhang},
  booktitle={The Fourteenth International Conference on Learning Representations},
  year={2026}
}

@inproceedings{bae2024dsine,
    title     = {Rethinking Inductive Biases for Surface Normal Estimation},
    author    = {Gwangbin Bae and Andrew J. Davison},
    booktitle = {IEEE/CVF Conference on Computer Vision and Pattern Recognition (CVPR)},
    year      = {2024}
}

@inproceedings{zhou2018stereo,
    Author = {Zhou, Tinghui and Tucker, Richard and Flynn, John and Fyffe, Graham and Snavely, Noah},
    Title = {Stereo Magnification: Learning View Synthesis using Multiplane Images},
    Booktitle = {SIGGRAPH},
    Year = {2018}
}

@inproceedings{jensen2014large,
  title={Large scale multi-view stereopsis evaluation},
  author={Jensen, Rasmus and Dahl, Anders and Vogiatzis, George and Tola, Engil and Aan{\ae}s, Henrik},
  booktitle={2014 IEEE Conference on Computer Vision and Pattern Recognition},
  pages={406--413},
  year={2014},
  organization={IEEE}
}

@inproceedings{zhang2018perceptual,
  title={The Unreasonable Effectiveness of Deep Features as a Perceptual Metric},
  author={Zhang, Richard and Isola, Phillip and Efros, Alexei A and Shechtman, Eli and Wang, Oliver},
  booktitle={CVPR},
  year={2018}
}

@article{yao2020blendedmvs,
  title={BlendedMVS: A Large-scale Dataset for Generalized Multi-view Stereo Networks},
  author={Yao, Yao and Luo, Zixin and Li, Shiwei and Zhang, Jingyang and Ren, Yufan and Zhou, Lei and Fang, Tian and Quan, Long},
  journal={Computer Vision and Pattern Recognition (CVPR)},
  year={2020}
}

@inproceedings{gu2026sparsesurf,
  title={SparseSurf: Sparse-View 3D Gaussian Splatting for Surface Reconstruction},
  author={Gu, Meiying and Zhang, Jiawei and Li, Jiahe and Yu, Xiaohan and Luo, Haonan and Zheng, Jin and Bai, Xiao},
  booktitle={Proceedings of the AAAI Conference on Artificial Intelligence},
  volume={40},
  number={6},
  pages={4311--4319},
  year={2026}
}

@InProceedings{10.1007/978-3-319-46487-9_31,
author="Sch{\"o}nberger, Johannes L.
and Zheng, Enliang
and Frahm, Jan-Michael
and Pollefeys, Marc",
editor="Leibe, Bastian
and Matas, Jiri
and Sebe, Nicu
and Welling, Max",
title="Pixelwise View Selection for Unstructured Multi-View Stereo",
booktitle="Computer Vision -- ECCV 2016",
year="2016",
publisher="Springer International Publishing",
address="Cham",
pages="501--518",
isbn="978-3-319-46487-9"
}

@InProceedings{Jain_2021_ICCV,
    author    = {Jain, Ajay and Tancik, Matthew and Abbeel, Pieter},
    title     = {Putting NeRF on a Diet: Semantically Consistent Few-Shot View Synthesis},
    booktitle = {Proceedings of the IEEE/CVF International Conference on Computer Vision (ICCV)},
    month     = {October},
    year      = {2021},
    pages     = {5885-5894}
}

@InProceedings{Niemeyer2021Regnerf,
    author    = {Michael Niemeyer and Jonathan T. Barron and Ben Mildenhall and Mehdi S. M. Sajjadi and Andreas Geiger and Noha Radwan},  
    title     = {RegNeRF: Regularizing Neural Radiance Fields for View Synthesis from Sparse Inputs},
    booktitle = {Proc. IEEE Conf. on Computer Vision and Pattern Recognition (CVPR)},
    year      = {2022},
}

@InProceedings{Yang2023FreeNeRF,
    author    = {Jiawei Yang and Marco Pavone and Yue Wang},
    title     = {FreeNeRF: Improving Few-shot Neural Rendering with Free Frequency Regularization},
    booktitle = {Proc. IEEE Conf. on Computer Vision and Pattern Recognition (CVPR)},
    year      = {2023},
}

@inproceedings{wang2022sparsenerf,
   author    = {Wang, Guangcong and Chen, Zhaoxi and Loy, Chen Change and Liu, Ziwei},
   title     = {SparseNeRF: Distilling Depth Ranking for Few-shot Novel View Synthesis},
   booktitle = {IEEE/CVF International Conference
on Computer Vision (ICCV)},   
   year      = {2023},
  }

@INPROCEEDINGS{11095032,
  author={Wu, Jiang and Li, Rui and Zhu, Yu and Guo, Rong and Sun, Jinqiu and Zhang, Yanning},
  booktitle={2025 IEEE/CVF Conference on Computer Vision and Pattern Recognition (CVPR)}, 
  title={Sparse2DGS: Geometry-Prioritized Gaussian Splatting for Surface Reconstruction from Sparse Views}, 
  year={2025},
  volume={},
  number={},
  pages={11307-11316},
  doi={10.1109/CVPR52734.2025.01056}}

@inproceedings{Dai2024GaussianSurfels,
  author = {Dai, Pinxuan and Xu, Jiamin and Xie, Wenxiang and Liu, Xinguo and Wang, Huamin and Xu, Weiwei},
  title = {High-quality Surface Reconstruction using Gaussian Surfels},
  publisher = {Association for Computing Machinery},
  booktitle = {ACM SIGGRAPH 2024 Conference Papers},
  year = {2024},
  articleno = {22},
  numpages = {11}
}

@article{yao2018mvsnet,
  title={MVSNet: Depth Inference for Unstructured Multi-view Stereo},
  author={Yao, Yao and Luo, Zixin and Li, Shiwei and Fang, Tian and Quan, Long},
  journal={European Conference on Computer Vision (ECCV)},
  year={2018}
}

@inproceedings{ding2022transmvsnet,
  title={Transmvsnet: Global context-aware multi-view stereo network with transformers},
  author={Ding, Yikang and Yuan, Wentao and Zhu, Qingtian and Zhang, Haotian and Liu, Xiangyue and Wang, Yuanjiang and Liu, Xiao},
  booktitle={Proceedings of the IEEE/CVF Conference on Computer Vision and Pattern Recognition},
  pages={8585--8594},
  year={2022}
}

@inproceedings{monomvsnet,
    author    = {Jiang, Jianfei and Liu, Qiankun and Yu, Haochen and Liu, Hongyuan and Wang, Liyong and Chen, Jiansheng and Ma, Huimin},
    title     = {MonoMVSNet: Monocular Priors Guided Multi-View Stereo Network},
    booktitle = {Proceedings of the IEEE/CVF International Conference on Computer Vision (ICCV)},
    month     = {October},
    year      = {2025},
    pages     = {27806-27816}
}

@InProceedings{Ren_2023_CVPR,
    author    = {Ren, Yufan and Wang, Fangjinhua and Zhang, Tong and Pollefeys, Marc and S\"usstrunk, Sabine},
    title     = {VolRecon: Volume Rendering of Signed Ray Distance Functions for Generalizable Multi-View Reconstruction},
    booktitle = {Proceedings of the IEEE/CVF Conference on Computer Vision and Pattern Recognition (CVPR)},
    month     = {June},
    year      = {2023},
    pages     = {16685-16695}
}

@article{liang2023retr,
  title={Retr: Modeling rendering via transformer for generalizable neural surface reconstruction},
  author={Liang, Yixun and He, Hao and Chen, Yingcong},
  journal={Advances in neural information processing systems},
  volume={36},
  pages={62332--62351},
  year={2023}
}

@inproceedings{na2024uforecon,
  title={UFORecon: Generalizable Sparse-View Surface Reconstruction from Arbitrary and Unfavorable Sets},
  author={Na, Youngju and Kim, Woo Jae and Han, Kyu Beom and Ha, Suhyeon and Yoon, Sung-Eui},
  booktitle={Proceedings of the IEEE/CVF Conference on Computer Vision and Pattern Recognition},
  pages={5094--5104},
  year={2024}
}

@article{Yu2024GOF,
  author    = {Yu, Zehao and Sattler, Torsten and Geiger, Andreas},
  title     = {Gaussian Opacity Fields: Efficient Adaptive Surface Reconstruction in Unbounded Scenes},
  journal   = {ACM Transactions on Graphics},
  year      = {2024},
}

@InProceedings{Long_2026_CVPR,
    author    = {Long, Wei and Wu, Haifeng and Jiang, Shiyin and Zhang, Jinhua and Ji, Xinchun and Gu, Shuhang},
    title     = {IDESplat: Iterative Depth Probability Estimation for Generalizable 3D Gaussian Splatting},
    booktitle = {Proceedings of the IEEE/CVF Conference on Computer Vision and Pattern Recognition (CVPR)},
    month     = {June},
    year      = {2026},
    pages     = {33248-33258}
}

@article{depth_anything_v2,
  title={Depth Anything V2},
  author={Yang, Lihe and Kang, Bingyi and Huang, Zilong and Zhao, Zhen and Xu, Xiaogang and Feng, Jiashi and Zhao, Hengshuang},
  journal={arXiv:2406.09414},
  year={2024}
}

@inproceedings{schoeps2017cvpr,
  author = {Thomas Sch\"ops and Johannes L. Sch\"onberger and Silvano Galliani and Torsten Sattler and Konrad Schindler and Marc Pollefeys and Andreas Geiger},
  title = {A Multi-View Stereo Benchmark with High-Resolution Images and Multi-Camera Videos},
  booktitle = {Conference on Computer Vision and Pattern Recognition (CVPR)},
  year = {2017}
}

@inproceedings{huang2025fatesgs,
    title={FatesGS: Fast and Accurate Sparse-View Surface Reconstruction Using Gaussian Splatting with Depth-Feature Consistency},
    author={Han Huang and Yulun Wu and Chao Deng and Ge Gao and Ming Gu and Yu-Shen Liu},
    booktitle={Proceedings of the AAAI Conference on Artificial Intelligence},
    year={2025}
}

@InProceedings{Liu_2025_CVPR,
    author    = {Liu, Yifan and Fan, Keyu and Yu, Weihao and Li, Chenxin and Lu, Hao and Yuan, Yixuan},
    title     = {MonoSplat: Generalizable 3D Gaussian Splatting from Monocular Depth Foundation Models},
    booktitle = {Proceedings of the IEEE/CVF Conference on Computer Vision and Pattern Recognition (CVPR)},
    month     = {June},
    year      = {2025},
    pages     = {21570-21579}
}

@InProceedings{Li_2024_CVPR,
    author    = {Li, Jiahe and Zhang, Jiawei and Bai, Xiao and Zheng, Jin and Ning, Xin and Zhou, Jun and Gu, Lin},
    title     = {DNGaussian: Optimizing Sparse-View 3D Gaussian Radiance Fields with Global-Local Depth Normalization},
    booktitle = {Proceedings of the IEEE/CVF Conference on Computer Vision and Pattern Recognition (CVPR)},
    month     = {June},
    year      = {2024},
    pages     = {20775-20785}
}

@inproceedings{zhang2024cor,
  title={Cor-gs: sparse-view 3d gaussian splatting via co-regularization},
  author={Zhang, Jiawei and Li, Jiahe and Yu, Xiaohan and Huang, Lei and Gu, Lin and Zheng, Jin and Bai, Xiao},
  booktitle={European conference on computer vision},
  pages={335--352},
  year={2024},
  organization={Springer}
}

@inproceedings{gu2020cascade,
  title={Cascade cost volume for high-resolution multi-view stereo and stereo matching},
  author={Gu, Xiaodong and Fan, Zhiwen and Zhu, Siyu and Dai, Zuozhuo and Tan, Feitong and Tan, Ping},
  booktitle={Proceedings of the IEEE/CVF Conference on Computer Vision and Pattern Recognition},
  pages={2495--2504},
  year={2020}
}

@inproceedings{zhu2024fsgs,
  title={Fsgs: Real-time few-shot view synthesis using gaussian splatting},
  author={Zhu, Zehao and Fan, Zhiwen and Jiang, Yifan and Wang, Zhangyang},
  booktitle={European conference on computer vision},
  pages={145--163},
  year={2024},
  organization={Springer}
}

@inproceedings{szymanowicz24splatter,
      title={Splatter Image: Ultra-Fast Single-View 3D Reconstruction},
      author={Stanislaw Szymanowicz and Christian Rupprecht and Andrea Vedaldi},
      year={2024},
      booktitle={The IEEE/CVF Conference on Computer Vision and Pattern Recognition (CVPR)},
}

@inproceedings{tang2025hisplat,
  title={Hisplat: Hierarchical 3d gaussian splatting for generalizable sparse-view reconstruction},
  author={Tang, Shengji and Ye, Weicai and Ye, Peng and Lin, Weihao and Zhou, Yang and Chen, Tao and Ouyang, Wanli},
  booktitle={International Conference on Learning Representations},
  volume={2025},
  pages={48436--48449},
  year={2025}
}

@inproceedings{huang2024neusurf,
    title={NeuSurf: On-Surface Priors for Neural Surface Reconstruction from Sparse Input Views},
    author={Huang, Han and Wu, Yulun and Zhou, Junsheng and Gao, Ge and Gu, Ming and Liu, Yu-Shen},
    booktitle={Proceedings of the AAAI Conference on Artificial Intelligence},
    volume={38},
    number={3},
    pages={2312--2320},
    year={2024}
}

@INPROCEEDINGS{517097,
  author={Collins, R.T.},
  booktitle={Proceedings CVPR IEEE Computer Society Conference on Computer Vision and Pattern Recognition}, 
  title={A space-sweep approach to true multi-image matching}, 
  year={1996},
  volume={},
  number={},
  pages={358-363},
  doi={10.1109/CVPR.1996.517097},
  ISSN={1063-6919},
  month={June},}

@INPROCEEDINGS{8099589,
  author={Lin, Tsung-Yi and Dollár, Piotr and Girshick, Ross and He, Kaiming and Hariharan, Bharath and Belongie, Serge},
  booktitle={2017 IEEE Conference on Computer Vision and Pattern Recognition (CVPR)}, 
  title={Feature Pyramid Networks for Object Detection}, 
  year={2017},
  volume={},
  number={},
  pages={936-944},
  doi={10.1109/CVPR.2017.106}}

@article{zhang2026mesh,
  title={Mesh Splatting for End-to-end Multiview Surface Reconstruction},
  author={Zhang, Ruiqi and Wu, Jiacheng and Chen, Jie},
  journal={arXiv preprint arXiv:2601.21400},
  year={2026}
}

@article{zhao2023ntpp,
  title={NTPP-MVSNet: multi-view stereo network based on neighboring tangent plane propagation},
  author={Zhao, Qi and Deng, Yangyan and Yang, Yifan and Li, Yawei and Yuan, Ding},
  journal={Applied Sciences},
  volume={13},
  number={14},
  pages={8388},
  year={2023},
  publisher={MDPI}
}

@article{wei2019joint,
  title={Joint bilateral propagation upsampling for unstructured multi-view stereo: M. Wei et al.},
  author={Wei, Mengqiang and Yan, Qingan and Luo, Fei and Song, Chengfang and Xiao, Chunxia},
  journal={The Visual Computer},
  volume={35},
  number={6},
  pages={797--809},
  year={2019},
  publisher={Springer}
}

@inproceedings{NEURIPS2025_fd66319d,
 author = {Dai, Chensheng and Zhang, Shengjun and Chen, Min and Duan, Yueqi},
 booktitle = {Advances in Neural Information Processing Systems},
 doi = {10.52202/085713-5771},
 editor = {D. Belgrave and C. Zhang and H. Lin and R. Pascanu and P. Koniusz and M. Ghassemi and N. Chen},
 pages = {173477--173504},
 publisher = {Curran Associates, Inc.},
 title = {SurfelSplat: Learning Efficient and Generalizable Gaussian Surfel Representations for Sparse-View Surface Reconstruction},
 url = {https://proceedings.neurips.cc/paper_files/paper/2025/file/fd66319debf47fcd291785b8ee76cfee-Paper-Conference.pdf},
 volume = {38, Main Conference},
 year = {2025}
}

@INPROCEEDINGS{10376752,
  author={Ren, Chunlin and Xu, Qingshan and Zhang, Shikun and Yang, Jiaqi},
  booktitle={2023 IEEE/CVF International Conference on Computer Vision (ICCV)}, 
  title={Hierarchical Prior Mining for Non-local Multi-View Stereo}, 
  year={2023},
  volume={},
  number={},
  pages={3588-3597},
  doi={10.1109/ICCV51070.2023.00334}}

@ARTICLE{11344745,
  author={Yang, Jiaqi and He, Yanan and Ren, Chunlin and Xu, Qingshan and Quan, Siwen and Zhang, Xiyu and Zhang, Yanning},
  journal={IEEE Transactions on Pattern Analysis and Machine Intelligence}, 
  title={A Hierarchical Prior Mining Approach for Non-Local Multi-View Stereo}, 
  year={2026},
  volume={48},
  number={5},
  pages={5225-5242},
  doi={10.1109/TPAMI.2026.3652616}}

@article{zhang2026mac1to,
  title={{MAC1toK}: relax feature matching with maximal cliques for {3D} registration},
  author={Zhang, Xiyu and Xia, Zhiyi and Wang, Zhengbao and Deng, Jiwei and Quan, Siwen and Xu, Qingshan and Yang, Jiaqi},
  journal={Visual Intelligence},
  volume={4},
  number={1},
  pages={24},
  year={2026},
  publisher={Springer}
}

@ARTICLE{11390683,
  author={Zhou, Weiyu and Yang, Yongqing and Hu, Tao and Hui, Pu and Jin, Jian and Cao, Yu and Yan, Qingsen and Zhang, Yanning},
  journal={IEEE Transactions on Circuits and Systems for Video Technology}, 
  title={High Dynamic Range Imaging via Spatial-Frequency Interaction}, 
  year={2026},
  volume={36},
  number={6},
  pages={7778-7789},
  doi={10.1109/TCSVT.2026.3663210}}
\bibliographystyle{iclr2027_conference}

\clearpage
\appendix
\section{Appendix}
\raggedbottom
\label{app:experimental_details}

\subsection{Datasets}
\label{app:datasets}

\paragraph{DTU.}
DTU~\citep{jensen2014large} is an object-centric multi-view dataset containing
124 scenes captured under varying lighting conditions. Following
Sparse2DGS~\citep{11095032}, we use
scans 24, 37, 40, 55, 63, 65, 69, 83, 97, 105, 106, 110, 114, 118, and 122
as the test set and the remaining 109 scenes for fine-tuning. For three-view
reconstruction, we follow the previous setting and use views 23, 24, and 33.
For the more challenging two-view setting, we use views 16 and 36, which have
little overlap. For all feed-forward GS methods, the input views are resized to
$512\times640$. We normalize the DTU camera coordinate scale by a factor of
$1/200$ to match the model and set the initial depth search range to
$[2.125,4.525]$. Other baseline methods retain their original experimental
settings.

\paragraph{BlendedMVS.}
BlendedMVS~\citep{yao2020blendedmvs} is a large-scale MVS dataset designed for
generalized multi-view stereo networks. It contains 17k MVS training samples
from 113 scenes spanning architectures, sculptures, and small objects.
Following \citet{zhang2026mesh}, we use 18 BlendedMVS test
scenes: Basketball, Bear, Bread, Camera, Clock, Cow, Dog, Doll, Dragon,
Durian, Fountain, Gundam, House, Jade, Man, Monster, Sculpture, and Stone.
We form view triplets using the official camera
poses and sample 10 triplets per scene without replacement. For BlendedMVS,
we resize each input image to $576\times768$, extract meshes, and report
absolute relative depth error and mean angular error for normals derived from
depth to assess cross-dataset generalization.

\paragraph{ETH3D.}
ETH3D~\citep{schoeps2017cvpr} is a real-world MVS benchmark covering indoor and
outdoor scenes captured with high-resolution images and multi-camera videos.
We randomly select three images as input and resize them to $512\times768$. We
use these samples to assess zero-shot depth estimation and normal prediction
on unseen scenes.

\subsection{Implementation Details}
\label{app:implementation_details}

\paragraph{Model architecture.}
We follow the CNN--Transformer multi-view encoder architecture of
DepthSplat~\citep{xu2024depthsplat} and augment it
with GCNS and TDP. In the multi-view matching
branch, we uniformly sample 128 depth hypotheses between the near and far
bounds in relative inverse-depth space and construct a cost volume using
plane-sweep stereo~\citep{517097}. In the monocular branch, we initialize the
ViT-S backbone
with pretrained Depth Anything V2-Small weights~\citep{depth_anything_v2} to
extract monocular features.

\paragraph{Gradient detachment.}
In GCNS, we detach the depth-derived normals before
low-pass filtering. The resulting geometric reference serves as the target
for $\mathcal{L}_{\mathrm{geo}}$ and guides monocular normal calibration.
We also detach the calibrated monocular target before computing
$\mathcal{L}_{\mathrm{mono}}$. These detachments block gradients from both
normal losses to the depth predictor through their target branches.
In TDP, we detach the predicted normals before constructing tangent-plane
hypotheses and computing chained normal confidence. During training, we use
the chained normal confidence in Eq.~(\ref{eq:normal_chain_confidence}) and
the reprojection confidence in Eq.~(\ref{eq:multiview_reprojection_confidence})
as detached weights for propagation votes in the forward pass.

\paragraph{Edge-aware low-pass operator.}
Inspired by the complementarity of spatial and frequency information
explored in other visual tasks~\citep{11390683}, we employ edge-aware
low-pass filtering to disentangle coarse geometric structures from
fine-grained normal details.
The operator $\mathcal B(\cdot)$ is implemented as two full-resolution
RGB-guided $3\times3$ atrous filtering passes with dilation rates 1 and 2.
Each pass uses the spatial kernel
$\left[\begin{smallmatrix}1&2&1\\2&4&2\\1&2&1\end{smallmatrix}\right]$ and
the color weight
$\exp(-\lVert\mathbf I_p-\mathbf I_q\rVert_1/(3\tau_c))$, where
$\tau_c=0.1$. We use
replication padding for images, normals, and reliability maps, so the output
retains the input resolution without introducing invalid image boundaries.

\paragraph{Depth reliability and valid masks.}
We back-project the predicted depth into camera space and estimate horizontal
and vertical tangents from its immediate neighbors. A neighbor is valid only
when its depth is finite and positive and its relative difference from the
center depth is below 0.05. Central differences are used when both neighbors
are valid and one-sided differences otherwise. The geometry normal is valid
only when both tangent directions are available and their cross product is
non-degenerate. Thus, invalid neighborhoods and depth discontinuities form a
hard validity mask $m^d$. We additionally compute the normalized entropy $u_p$
from the depth matching distribution at the coarse depth prediction stage and
define the soft depth reliability as
$r_p^d=0.1+0.9(1-u_p)^2$. The weight used by $\mathcal B$ is
$w_p^d=m_p^d r_p^d m_p^{\mathrm{fg}}$, where $m^{\mathrm{fg}}$ is the
foreground mask when available.

\paragraph{Depth hypothesis validation and refinement.}
We sample 9 candidates from each pixel's local relative-inverse-depth
domain. We concatenate the coarse-scale monocular and multi-view features and
pass them through an FPN~\citep{8099589} to construct full-resolution
32-channel matching
descriptors. These source-view descriptors are warped for each candidate,
divided into 8 channel groups. We concatenate the local matching volume
with the propagation prior and normalized
candidate coordinates. A lightweight 3D CNN with 16 hidden channels and three
separable residual blocks aggregates along the candidate and spatial axes and
predicts residual candidate logits. The softmax expectation of the resulting
distribution gives a relative inverse-depth residual, which is weighted by its
entropy-derived confidence to update the coarse depth.

\paragraph{Normal evaluation.}
For the normal ablation, we rasterize the official DTU ground-truth point cloud
into each evaluation camera to obtain a z-buffered depth map, and derive
ground-truth normals in camera coordinates. Pixels are
discarded when the center or any required neighbor has invalid depth, when a
relative depth jump exceeds 0.05, or when the resulting cross product is
degenerate. We compute the oriented angular error
$\arccos(\mathbf n_{\mathrm{pred}}^\top\mathbf n_{\mathrm{gt}})$ in degrees,
over the intersection of the DTU
foreground mask, valid ground-truth normals.
The reported MAE is aggregated over all valid pixels rather than averaging
per-view means.

\subsection{Baselines}
\label{app:baselines}

We compare with representative methods from four families: the MVS-based
methods COLMAP~\citep{10.1007/978-3-319-46487-9_31},
TransMVSNet~\citep{ding2022transmvsnet}, and
MonoMVSNet~\citep{monomvsnet}; the
optimization-based methods 2DGS~\citep{Huang2DGS2024},
GOF~\citep{Yu2024GOF}, PGSR~\citep{10747190},
Gaussian Surfel~\citep{Dai2024GaussianSurfels},
Sparse2DGS~\citep{11095032}, FatesGS~\citep{huang2025fatesgs}, and
SparseSurf~\citep{gu2026sparsesurf}; the implicit reconstruction methods
VolRecon~\citep{Ren_2023_CVPR},
ReTR~\citep{liang2023retr}, and
UFORecon~\citep{na2024uforecon}; and the
feed-forward Gaussian methods MVSplat~\citep{chen2024mvsplat},
MeshSplat~\citep{chang2026meshsplat},
DepthSplat~\citep{xu2024depthsplat},
IDESplat~\citep{Long_2026_CVPR}, and
SurfSplat~\citep{he2026surfsplat}.

\paragraph{Fine-tuning feed-forward Gaussian baselines.}
For a fair comparison on the DTU test set, we fine-tune the recent feed-forward
GS baselines using the same setting as CoSplat. Each method is initialized from
its officially released pretrained weights and fine-tuned 10k iterations with a batch size of
4 and a learning rate of $2\times10^{-4}$. We retain each method's original
loss, denoted by $\mathcal{L}_{\mathrm{pre}}$, and add the $L_1$ depth loss
commonly used in feed-forward reconstruction. The final objective is
$\mathcal{L}=\mathcal{L}_{\mathrm{pre}}+\mathcal{L}_{\mathrm{depth}}$.

\paragraph{Depth-Range Rescaling.}
The feed-forward Gaussian baselines are pretrained on scenes whose depth
ranges differ substantially from DTU, which contributes to their weaker
zero-shot reconstruction. In particular, the learned DPT upsampling heads of
DepthSplat and SurfSplat add an inverse-depth residual whose magnitude
is tied to the training range.
Similarly, MVSplat and MeshSplat use U-Net-based depth
refinement to predict inverse-depth residuals whose magnitudes are tied to
the training range.
To ensure a fair comparison of zero-shot performance,
we apply Depth-Range Rescaling to these methods.
For their range-rescaled variants, we rescale
this residual by $\Delta\rho_{\mathrm{test}}/\Delta\rho_{\mathrm{train}}$, where
$\Delta\rho=1/d_{\mathrm{near}}-1/d_{\mathrm{far}}$, before adding it to the
bilinearly upsampled coarse prediction and clamping the result to the test
range.

\paragraph{Zero-shot on DTU.}
Matched fine-tuning and depth-range rescaling address different sources of
mismatch for a fair comparison. The former aligns target-domain optimization,
whereas the latter retains zero-shot evaluation and corrects the depth-range
mismatch without updating model weights. Table~\ref{tab:zero_shot_dtu_appendix}
reports the zero-shot results. Range rescaling reduces the mean CD of
DepthSplat from 9.58 to 1.72 and that of SurfSplat from 9.25 to
1.72. MVSplat provides an official DTU evaluation
configuration. Range rescaling increases its mean CD, so we report the
results from the original configuration in the main text. For MeshSplat,
range rescaling reduces the mean CD from 3.61 to 3.44.
Ours obtains the lowest mean CD of 1.39.

\begin{table}[H]
    \centering
    \small
    \setlength{\tabcolsep}{3pt}
    \caption{Comparison of zero-shot results on DTU with 3 views setting. $^{*}$
    denotes results with range-rescaled depth residuals.}
    \label{tab:zero_shot_dtu_appendix}
    \resizebox{\linewidth}{!}{%
    \begin{tabular}{@{}l*{16}{c}c@{}}
        \toprule
        Method & 24 & 37 & 40 & 55 & 63 & 65 & 69 & 83 & 97 & 105 & 106 & 110 & 114 & 118 & 122 & Mean & Time \\
        \midrule
        MVSplat & 3.56 & 4.81 & 4.10 & 2.60 & 4.81 & 3.53 & 3.18 & 4.44
            & 2.96 & 2.65 & 3.04 & 2.66 & 3.41 & 2.98 & 3.22 & 3.46 & 0.4 s \\
        MVSplat$^{*}$ & 4.88 & 5.10 & 6.02 & 5.76 & 4.28 & 5.39 & 5.11 & 3.83
            & 3.33 & 3.85 & 5.16 & 5.12 & 5.35 & 5.00 & 5.97 & 4.94 & 0.4 s \\
        MeshSplat & 3.88 & 4.50 & 4.49 & 2.92 & 3.36 & 4.10 & 3.32 & 3.76
            & 4.10 & 2.09 & 4.13 & 1.92 & 5.71 & 2.70 & 3.15 & 3.61 & 1 s \\
        MeshSplat$^{*}$ & 2.66 & 4.11 & 4.24 & 4.39 & 3.30 & 4.53 & 3.13 & 3.02
            & 2.82 & 2.16 & 3.46 & 2.84 & 2.87 & 3.42 & 4.65 & 3.44 & 1 s \\
        DepthSplat & 7.17 & 9.41 & 7.76 & 9.76 & 9.87 & 8.00 & 12.70 & 9.68
            & 10.09 & 10.18 & 9.09 & 6.31 & 8.46 & 14.15 & 11.01 & 9.58 & 0.5 s \\
        DepthSplat$^{*}$ & 1.79 & 2.80 & 2.75 & 1.70 & 2.04 & 2.17 & 1.57 & 1.44
            & 1.42 & 0.88 & 1.57 & 1.87 & 0.78 & 1.33 & 1.71 & 1.72 & 0.5 s \\
        IDESplat & 2.10 & 3.81 & 3.90 & 1.25 & 3.44 & 2.24 & 1.48 & 1.27
            & 2.34 & 0.75 & 3.32 & 1.50 & 4.72 & 1.27 & 1.50 & 2.33 & 0.9 s \\
        SurfSplat & 11.35 & 8.14 & 7.46 & 8.08 & 7.79 & 7.35 & 9.67 & 10.88
            & 9.04 & 11.53 & 8.89 & 13.59 & 9.17 & 7.96 & 7.88 & 9.25 & 0.5 s \\
        SurfSplat$^{*}$ & 1.71 & 2.87 & 2.52 & 1.57 & 1.90 & 2.31 & 1.62 & 1.46
            & 1.35 & 0.90 & 1.67 & 1.71 & 0.92 & 1.55 & 1.77 & 1.72 & 0.5 s \\
        Ours & 1.21 & 2.35 & 1.64 & 1.19 & 1.63 & 2.15 & 1.24 & 1.23
            & 1.39 & 0.99 & 1.26 & 1.29 & 0.75 & 1.25 & 1.31 & 1.39 & 0.6 s \\
        \bottomrule
    \end{tabular}%
    }
\end{table}

\paragraph{Novel view synthesis.}
We also report novel-view synthesis performance on RE10K in
Table~\ref{tab:novel_view_synthesis}. Compared with the 3DGS-based
DepthSplat-S baseline, our method has lower PSNR and SSIM and higher LPIPS.
Although we do not isolate the source of this gap, it may arise because the
surface-constrained 2D Gaussian representation provides less flexibility for
appearance fitting, while our model does not explicitly regularize opacity.
As discussed in SurfSplat~\citep{he2026surfsplat}, highly opaque Gaussians can
dominate alpha blending and suppress deeper contributions, allowing the
network to reduce the rendering loss without learning fully view-consistent
geometry. We regard this rendering degradation as a limitation of the current
model.

\begin{table}[H]
    \centering
    \small
    \setlength{\tabcolsep}{10pt}
    \renewcommand{\arraystretch}{0.95}
    \caption{Novel-view synthesis comparison on RE10K.}
    \label{tab:novel_view_synthesis}
    \begin{tabular}{@{}lccc@{}}
        \toprule
        Method & PSNR $\uparrow$ & SSIM $\uparrow$ & LPIPS $\downarrow$ \\
        \midrule
        DepthSplat-S & 26.77 & 0.877 & 0.123 \\
        SurfSplat-S & 27.00 & 0.883 & 0.118 \\
        IDESplat & \textbf{27.80} & \textbf{0.893} & \textbf{0.108} \\
        Ours & 26.14 & 0.863 & 0.146 \\
        \bottomrule
    \end{tabular}
\end{table}

\subsection{Additional Results}
\label{app:additional_results}

\paragraph{Additional surface reconstruction results.}
Following the SurfelSplat evaluation protocol~\citep{NEURIPS2025_fd66319d},
we reconstruct meshes from views 0, 2, and 9 of each DTU test scene and
measure the distance from the reconstructed mesh to the ground-truth surface
(D2S). CoSplat achieves the lowest mean D2S among the compared methods
(Table~\ref{tab:surfelsplat_d2s}).

\begin{table}[H]
    \centering
    \small
    \setlength{\tabcolsep}{3pt}
    \caption{Per-scene D2S (mm) on DTU using input views 0, 2, and 9.
    Background colors indicate the \bestlegend, \secondlegend, and
    \thirdlegend~results.}
    \label{tab:surfelsplat_d2s}
    \resizebox{\linewidth}{!}{%
    \begin{tabular}{@{}l*{16}{c}@{}}
        \toprule
        Method & 24 & 37 & 40 & 55 & 63 & 65 & 69 & 83 & 97 & 105 & 106 & 110 & 114 & 118 & 122 & Mean \\
        \midrule
        VolRecon~\citep{Ren_2023_CVPR}
            & 1.41 & 3.24 & 1.76 & 1.43 & 1.66 & 2.25 & 1.42 & 1.81
            & 1.54 & 1.26 & 1.52 & 1.53 & 0.99 & 1.54 & 1.75 & 1.67 \\
        UFORecon~\citep{na2024uforecon}
            & \thirdcell{1.15} & 2.42 & 1.67 & 2.55 & 1.90 & 2.73 & 1.55 & 1.49
            & 2.16 & 0.95 & 2.22 & 1.98 & 1.40 & 2.11 & 2.32 & 1.91 \\
        2DGS~\citep{Huang2DGS2024}
            & 2.29 & 2.63 & 2.33 & 1.23 & 3.69 & 4.71 & 2.64 & 3.94
            & 3.55 & 3.92 & 3.95 & 2.68 & 2.37 & 3.15 & 2.21 & 3.02 \\
        FatesGS~\citep{huang2025fatesgs}
            & \secondcell{0.77} & \thirdcell{2.35} & \secondcell{1.43} & \thirdcell{1.00} & \thirdcell{1.31} & \thirdcell{2.06} & \secondcell{0.85} & \thirdcell{1.24}
            & \secondcell{1.06} & \thirdcell{0.83} & \thirdcell{1.22} & \bestcell{0.58} & \secondcell{0.64} & \thirdcell{0.99} & \thirdcell{1.32} & \thirdcell{1.18} \\
        SurfelSplat~\citep{NEURIPS2025_fd66319d}
            & 1.23 & \secondcell{1.69} & \thirdcell{1.63} & \secondcell{0.90} & \secondcell{1.24} & \secondcell{1.14} & \thirdcell{1.12} & \secondcell{1.18}
            & \thirdcell{1.13} & \secondcell{0.79} & \secondcell{0.84} & \thirdcell{1.02} & \thirdcell{0.98} & \secondcell{0.84} & \secondcell{1.04} & \secondcell{1.12} \\
        Ours
            & \bestcell{0.73} & \bestcell{0.84} & \bestcell{0.47} & \bestcell{0.31} & \bestcell{1.07} & \bestcell{0.87} & \bestcell{0.44} & \bestcell{1.03}
            & \bestcell{0.93} & \bestcell{0.43} & \bestcell{0.31} & \secondcell{0.60} & \bestcell{0.29} & \bestcell{0.42} & \bestcell{0.38} & \bestcell{0.61} \\
        \bottomrule
    \end{tabular}%
    }
\end{table}

\begin{figure}[H]
    \centering
    \includegraphics[width=\textwidth]{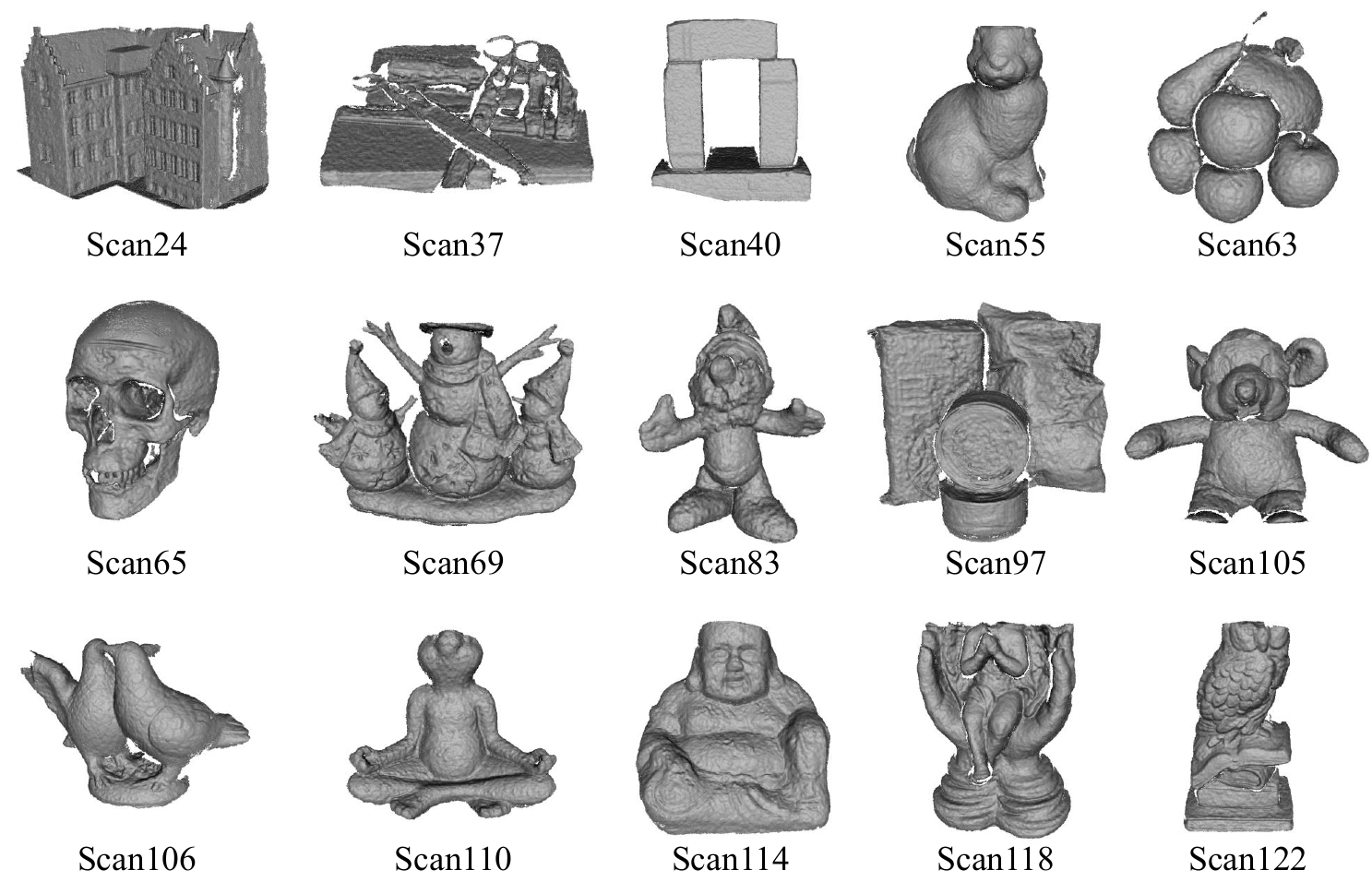}
    \caption{\textbf{Additional qualitative reconstruction results on DTU
    using three input views (large-overlap setting).}}
    \label{fig:appendix_view3}
\end{figure}

\begin{figure}[H]
    \centering
    \includegraphics[width=\textwidth]{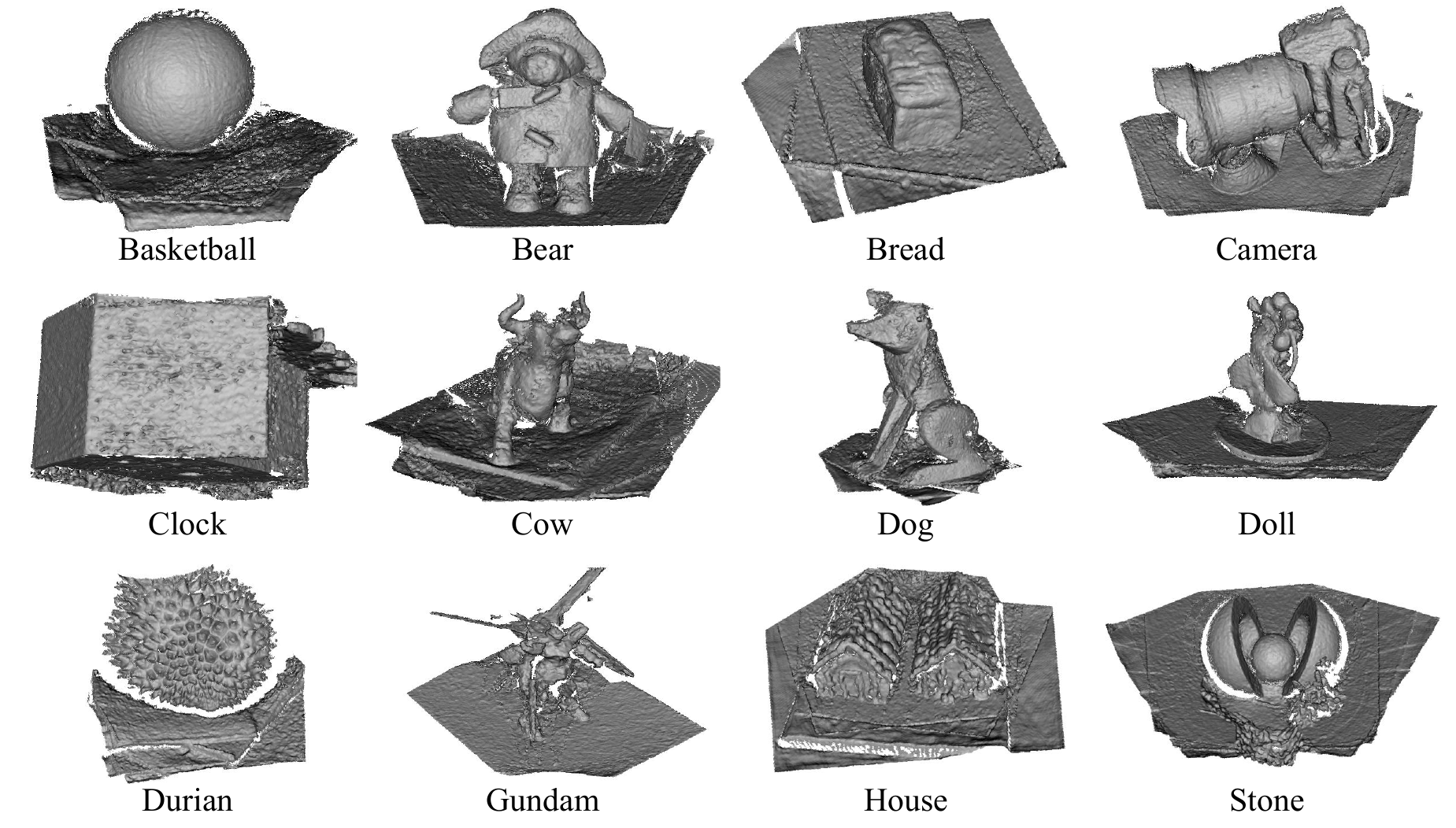}
    \caption{\textbf{Additional qualitative zero-shot reconstruction
    results on BlendedMVS.}}
    \label{fig:appendix_blendedmvs}
\end{figure}

\begin{figure}[H]
    \centering
    \includegraphics[width=\textwidth]{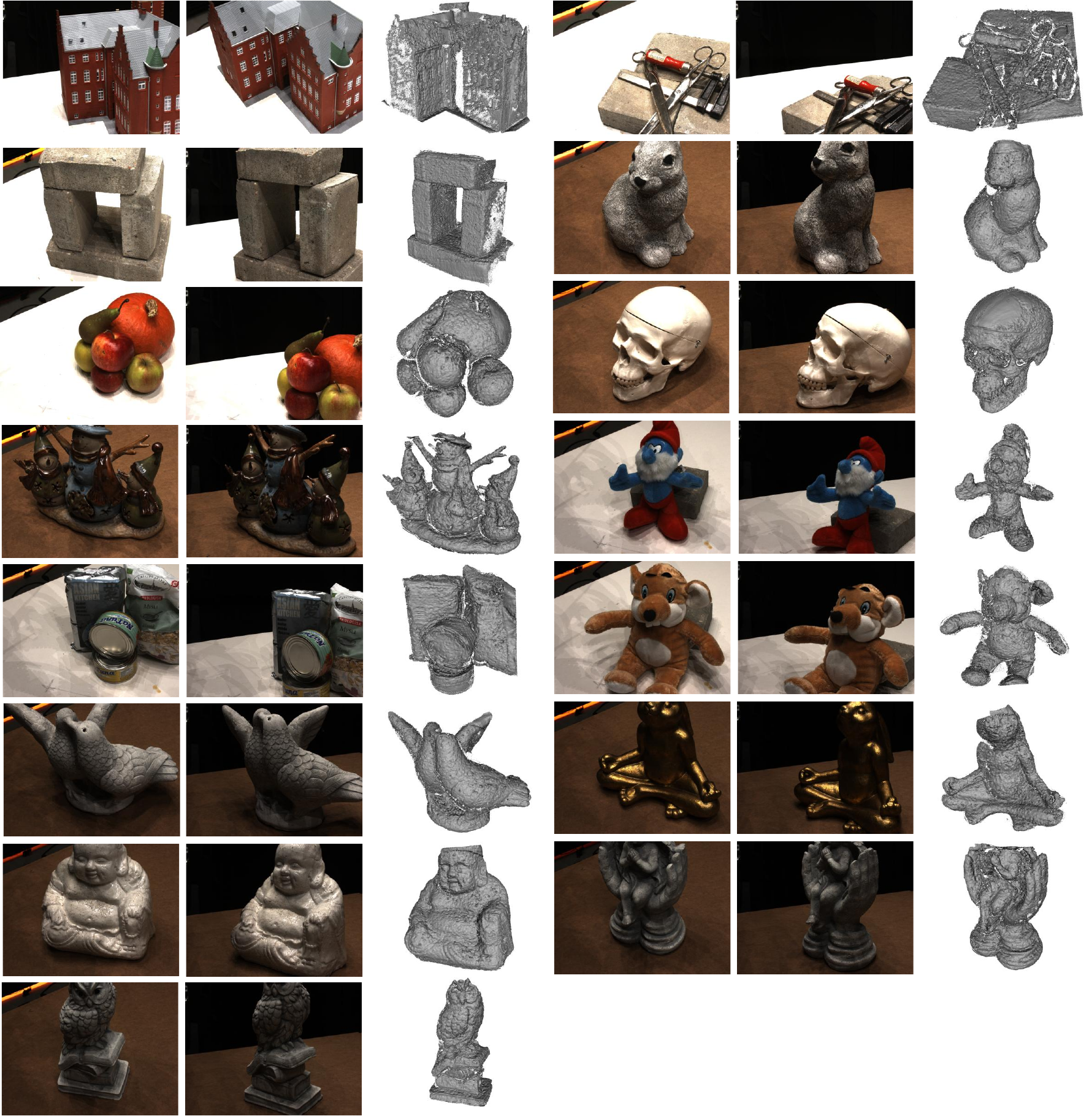}
    \caption{\textbf{Additional qualitative reconstruction results on DTU
    using two input views (little-overlap setting).}}
    \label{fig:appendix_view2}
\end{figure}

\end{document}